\pdfoutput=1
\RequirePackage{fix-cm}
\documentclass{article}
\usepackage{microtype}
\usepackage{graphicx}
\usepackage{booktabs}
\usepackage{tabularx}
\newcolumntype{Y}{>{\centering\arraybackslash}X}
\usepackage[table]{xcolor}
\usepackage{hyperref}

\usepackage[preprint]{icml2027}
\hypersetup{pdfsubject={Preprint}}

\usepackage{amsmath}
\usepackage{amssymb}
\usepackage{amsthm}
\usepackage[breakable]{tcolorbox}
\usepackage{placeins}

\definecolor{bestred}{HTML}{8C1D18}
\definecolor{secondblue}{HTML}{1D5B94}
\definecolor{sumtint}{HTML}{F3F4F6}
\definecolor{okteal}{HTML}{2A7B6F}
\definecolor{failplum}{HTML}{5E368A}
\definecolor{boxnavy}{HTML}{2B5B84}
\definecolor{boxbg}{HTML}{F4F8FB}

\newtcolorbox[use counter=corollary]{corollarybox}[2]{%
  breakable,
  colback=boxbg, colframe=boxnavy, coltitle=white,
  fonttitle=\bfseries\small, title={Corollary~\thetcbcounter: #1},
  label=#2,
  arc=2pt, boxrule=0.7pt, left=7pt, right=7pt, top=5pt, bottom=5pt}
\newtcolorbox{tocbox}{%
  colback=sumtint, colframe=boxnavy!80!black, coltitle=white,
  fonttitle=\bfseries\small, title=Appendix Contents,
  arc=2pt, boxrule=0.7pt, left=8pt, right=8pt, top=5pt, bottom=5pt}

\newcommand{\best}[1]{\textcolor{bestred}{\textbf{#1}}}
\newcommand{\mbest}[1]{{\color{bestred}\mathbf{#1}}}
\newcommand{\second}[1]{\textcolor{secondblue}{\underline{#1}\rule[-3.2pt]{0pt}{0pt}}}
\newcommand{\cmark}{\textcolor{okteal}{$\checkmark$}}
\newcommand{\xmark}{\textcolor{black!45}{$\times$}}
\newcommand{\miro}{Miro}
\renewcommand{\topfraction}{0.88}

\renewcommand{\bottomfraction}{0.60}
\renewcommand{\textfraction}{0.08}
\makeatletter
\newcommand{\keepwithlist}{\par\nobreak\@beginparpenalty=10000}
\makeatother

\icmltitlerunning{Miro: Predicted Covariates as an Internal Reference for Forecast Revision in Time Series World Models}

\begin{document}

\twocolumn[
\icmltitle{Miro: Predicted Covariates as an Internal Reference\texorpdfstring{\\}{ }for Forecast Revision in Time Series World Models}

\icmlsetsymbol{equal}{*}

\begin{icmlauthorlist}
\icmlauthor{Yangyou Liu}{scu}
\icmlauthor{Yutong Xia}{nus}
\icmlauthor{Yuankai Wu}{scu}
\end{icmlauthorlist}

\icmlaffiliation{scu}{College of Computer Science, Sichuan University, Chengdu, China}
\icmlaffiliation{nus}{National University of Singapore}
\icmlcorrespondingauthor{Yuankai Wu}{wuyk0@scu.edu.cn}

\icmlkeywords{Time Series Forecasting, World Models, Exogenous Covariates, Forecast Revision, Missing Forecasts}

\vskip 0.3in
]

\begin{NoHyper}\printAffiliationsAndNotice{}\end{NoHyper}

\begin{abstract}
Forecasting electricity prices or solar power often relies on external forecasts of future demand or weather, yet existing models treat incoming covariates as static inputs, bypassing internal covariate rollout or discarding it once an external forecast arrives. Even an accurate external forecast, however, carries opposite innovations depending on the model's prior expectation. We introduce \textbf{\miro{}}, a time series world model that brings horizon-wide state updating to future covariate space: it jointly predicts a coupled prior over future targets and covariates, updates predicted covariates via a Kalman-inspired gain, and revises targets from both updated covariates and their shift. Keeping both preserves the prior expectation even under full trust, while separating local covariate updates from a multi-step target gate lets nearby forecasts inform missing steps. Under a shared frozen prior, reading predicted covariates lowers five-task MSE from $0.271$ to $0.255$ with external forecasts (no average gain when zeroed); across 12 benchmarks, \miro{} improves clean accuracy over WorldTS and cuts strong-noise error by $19.8\%$ over noise-trained WorldTS.
\end{abstract}

\section{Introduction}
\label{sec:intro}

Real-world time series---from electricity markets to renewable grids---evolve as coupled dynamical systems driven by exogenous processes such as demand and weather \citep{olivares2023nbeatsx,ma2024fusionsf,lim2021tft}. A time series world model can therefore jointly predict \emph{both} future targets and future covariates from history, forming a coherent internal prior over the coupled future. Yet before the target materializes, known or externally forecasted future covariates routinely arrive. Rather than treating them as static inputs, we argue that a world model should possess the capability to \emph{update its latent future states} as incoming future covariates become available.

\begin{figure}[!ht]
\centering
\includegraphics[width=\columnwidth]{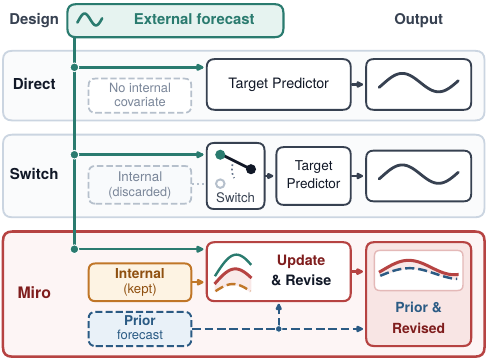}
\caption{\textbf{Static conditioning vs.\ prior-anchored state updating.} Direct designs lack an internal covariate state, and Switch designs discard it once an external forecast arrives. \miro{} keeps its internal covariate prior active to update states and output paired prior and revised forecasts.}
\label{fig:paradigm}
\end{figure}

Existing exogenous-aware models lack this state-updating capability (Figure~\ref{fig:paradigm}). Direct-conditioning architectures bypass internal covariate rollout altogether, mapping historical context and external forecasts directly to target predictions \citep{das2023tide,wang2024timexer,zhou2025crosslinear,cheng2026kite,zhu2026worldts}, including under exogenous dropout \citep{hu2026exodrop}. Switch-on-missing designs predict future covariates only to survive outages, discarding them the instant an external forecast arrives \citep{qiu2026dag,li2026gcgnet}. Both paradigms tacitly treat internal covariate prediction as redundant once external covariates are given---depriving the model of an internal reference state against which to update.

\begin{figure}[!ht]
\centering
\includegraphics[width=\columnwidth]{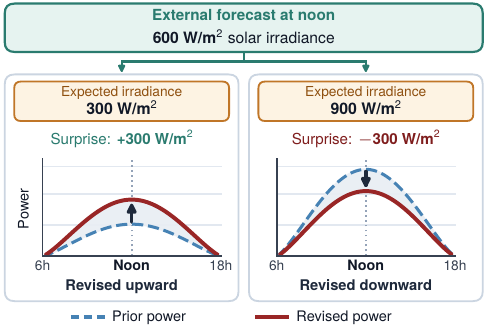}
\caption{\textbf{Even an exact external forecast carries opposite innovations depending on the prior.} A noon forecast of $600\,\mathrm{W/m}^2$ induces opposite surprises ($+300$ vs.\ $-300\,\mathrm{W/m}^2$) and opposite power revisions depending on the model's expected irradiance. Illustrative example.}
\label{fig:motivation}
\end{figure}

Classical state estimation rests on a fundamentally different principle. In Kalman filtering \citep{kalman1960new} and Bayesian state-space inference \citep{rangapuram2018deep,becker2019rkn,ganics2021bvar}, new evidence never acts in isolation: a model \emph{predicts} a coupled prior state, measures the \emph{innovation} (surprise) against its expectation, weights it by an uncertainty-aware gain, and propagates that shift to coupled variables. Crucially, this internal expectation matters even when external covariates are exact. Two solar plants receiving the same accurate noon forecast of $600\,\mathrm{W/m}^2$ (Figure~\ref{fig:motivation}) experience opposite surprises---$+300$ vs.\ $-300\,\mathrm{W/m}^2$ relative to priors of $300$ and $900\,\mathrm{W/m}^2$---calling for opposite power revisions. Because direct-conditioning models see the same history, whether explicit predicted covariates aid revision must be tested under a fixed prior.

Inspired by this predict--update paradigm, we introduce \textbf{\miro{}}, a time series world model that brings horizon-wide state updating to future \emph{covariate} space rather than filtering past targets sequentially \citep{becker2019rkn,wu2025k2vae}. First, shared latent dynamics jointly predict future targets and covariates from history, anchoring the prior forecast to an explicit internal expectation. Second, when external forecasts arrive, a bounded Kalman-inspired update gain updates the predicted covariates against their discrepancy. Third, a residual revision head reads both the updated covariates and their shift from expectation to revise the target, outputting paired prior and revised forecasts on shared weights in one pass. Because the prior remains recoverable from that pair even as the update gain approaches one, one formulation unifies accurate state updating, noise damping, partial gaps, and exact outage fallback.

Keeping covariate updates local while letting the target gate check external forecasts within 3 steps also clarifies missing horizons: a missing noon forecast keeps noon irradiance anchored to the prior expectation while adjacent hours still revise noon power. Controlled frozen-prior tests confirm that predicted covariates help primarily when external forecasts arrive, and evaluations across 12 numerical benchmarks and 10 real solar plants show consistent gains across clean, noisy, and missing external forecasts.

{\noindent\textbf{Contributions.}\keepwithlist
\begin{itemize}\setlength{\itemsep}{1.5pt}\setlength{\topsep}{2pt}
\item \textbf{The value of an internal reference state.} Controlled frozen-prior tests show that predicted covariates retain value when external forecasts arrive and map how gains vary across tasks and fusion interfaces.
\item \textbf{Horizon-wide covariate state updating.} \miro{} brings predict--update state updating to future covariate space, delivering paired prior and revised forecasts, aligned covariate states, and exact outage fallback in one pass.
\item \textbf{Decoupled revision under missing forecasts.} Separating same-step covariate anchoring from a multi-step target gate lets nearby forecasts bridge random gaps without distorting missing covariates and explains why early end benefits far less.
\end{itemize}}

\section{Related Work}
\label{sec:related}

\textbf{Exogenous-aware forecasting.}
Direct-conditioning forecasters (TiDE, TimeXer, CrossLinear, KITE, and WorldTS) map historical context and external forecasts directly to targets without maintaining an internal covariate state \citep{das2023tide,wang2024timexer,zhou2025crosslinear,cheng2026kite,zhu2026worldts}, while exogenous dropout improves noise resilience \citep{hu2026exodrop}. Switch-on-missing designs such as DAG \citep{qiu2026dag} and GCGNet \citep{li2026gcgnet} generate covariates during outages but switch them off once external forecasts arrive. Neither family retains an internal covariate prior against which to measure discrepancies and update future states (Figure~\ref{fig:paradigm}).

\textbf{State-space inference and time series world models.}
Kalman filtering \citep{kalman1960new}, conditional Bayesian VARs \citep{ganics2021bvar}, and neural state-space models (DSSM, RKN, and $\mathrm{K}^2\mathrm{VAE}$; \citealp{rangapuram2018deep,becker2019rkn,wu2025k2vae}) assimilate observations sequentially in \emph{target} latent space. Separately, action-conditioned world models simulate interventional rollouts that alter the future trajectory \citep{ni2026timeworld,zhang2026divergence}. \miro{} instead fixes the realized future, performs bounded predict--update assimilation jointly across the horizon in \emph{exogenous covariate} space, and propagates those shifts into target revisions.

\begin{figure*}[t]
\centering
\includegraphics[width=\textwidth]{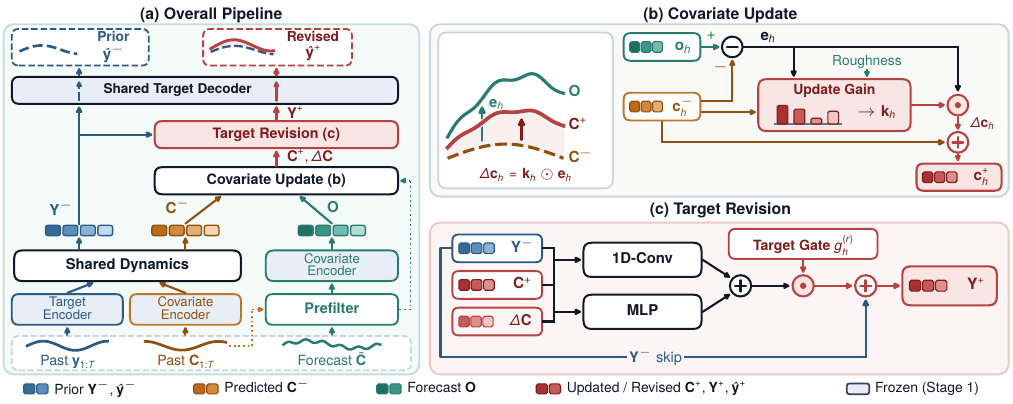}
\caption{\textbf{Forecast revision in \miro{}.} \textbf{(a)}~Shared dynamics predict targets and covariates from history. \textbf{(b)}~A learned gain controls how far each available forecast shifts the covariate state. \textbf{(c)}~The updated state and its shift jointly inform the target revision.}
\label{fig:arch}
\end{figure*}

\section{Method: Miro}
\label{sec:method}

\miro{} returns a prior and a revised target forecast in one pass (Figure~\ref{fig:arch}). Its own covariate predictions provide the reference for interpreting incoming forecasts.

\subsection{Predicting Targets and Covariates}
\label{sec:dynamics}

Over the past $T$ steps, we observe a target series $\mathbf{y}_{1:T} \in \mathbb{R}^T$ and $d_x$ covariates $\mathbf{C}_{1:T} \in \mathbb{R}^{T \times d_x}$. Two frozen causal patch encoders process the standardized histories separately \citep{zhu2026worldts}. After residual mixing across channels, a shared dynamics backbone predicts target states $\mathbf{Y}^- \in \mathbb{R}^{H \times d_y}$ and covariate states $\mathbf{C}^- \in \mathbb{R}^{H \times d_c}$ in parallel over all $H$ future steps (Equation~\eqref{eq:joint_prior}). Here $d_y$ and $d_c$ are the respective latent widths. The frozen target decoder maps $\mathbf{Y}^-$ to the prior forecast $\widehat{\mathbf{y}}^- \in \mathbb{R}^H$. Each row of $\mathbf{C}^-$ records the conditions anticipated at that step.

\subsection{Updating Covariates}
\label{sec:update_cov}

The external forecast $\widetilde{\mathbf{C}} \in \mathbb{R}^{H \times d_x}$ may be incomplete. At step $h \in \{1,\dots,H\}$, the mask $m_h \in \{0,1\}$ indicates availability. A prefilter compares the forecast's scale and first- and second-difference statistics with historical values to blend centered moving averages over available steps. The frozen covariate encoder maps the result to $\mathbf{O} \in \mathbb{R}^{H \times d_c}$ in the same space as $\mathbf{C}^-$.

We compare the encoded forecast $\mathbf{o}_h \in \mathbb{R}^{d_c}$ with the prior $\mathbf{c}_h^- \in \mathbb{R}^{d_c}$ at row $h$. Their masked difference, the \emph{innovation} $\mathbf{e}_h \in \mathbb{R}^{d_c}$, can reflect a genuine change or forecast noise. Two networks estimate uncertainty scales (Equation~\eqref{eq:pr_nets}). The prior scale $\mathbf{p}_h \in \mathbb{R}_{>0}^{d_c}$ depends on $\mathbf{c}_h^-$. The forecast scale $\mathbf{r}_h \in \mathbb{R}_{>0}^{d_c}$ depends on the innovation, its magnitude relative to the prior, and forecast roughness.

A Kalman-inspired gain $\mathbf{k}_h \in [0,1)^{d_c}$ weights each channel of the innovation \citep{kalman1960new}. This yields the shift $\Delta\mathbf{c}_h \in \mathbb{R}^{d_c}$ and updated state $\mathbf{c}_h^+ \in \mathbb{R}^{d_c}$.
\begin{equation}
\begin{aligned}
\mathbf{e}_h &= m_h(\mathbf{o}_h - \mathbf{c}_h^-), & k_{h,\ell} &= \frac{m_h p_{h,\ell}}{p_{h,\ell} + r_{h,\ell} + \varepsilon}, \\
\Delta\mathbf{c}_h &= \mathbf{k}_h \odot \mathbf{e}_h, & \mathbf{c}_h^+ &= \mathbf{c}_h^- + \Delta\mathbf{c}_h.
\end{aligned}
\label{eq:cov_update}
\end{equation}
Here $\ell \in \{1,\dots,d_c\}$ indexes channels, $\varepsilon = 10^{-4}$, and $\odot$ denotes elementwise multiplication. For a fixed prior scale, a larger forecast scale reduces the weight on an available forecast. At a missing step ($m_h = 0$), the gain vanishes and $\mathbf{c}_h^+ = \mathbf{c}_h^-$ regardless of nearby forecasts (Proposition~\ref{prop:missing_lead_gap}).

\subsection{Revising Target Forecasts}
\label{sec:revise_target}

When the gain is close to one, two different priors can yield nearly identical updated states for the same external forecast. Yet the shifts can point in opposite directions (Figure~\ref{fig:motivation}). Stacking the updated states and shifts over time gives $\mathbf{C}^+ \in \mathbb{R}^{H \times d_c}$ and $\Delta\mathbf{C} \in \mathbb{R}^{H \times d_c}$. The revision head receives a feature matrix $\mathbf{U} \in \mathbb{R}^{H \times (d_y + 2d_c)}$ from which the covariate prior is exactly recoverable.
\[
\mathbf{U} = [\, \mathbf{Y}^-,\; \mathbf{C}^+,\; \Delta\mathbf{C} \,], \qquad \mathbf{C}^- = \mathbf{C}^+ - \Delta\mathbf{C}.
\]
A temporal convolution on $\mathbf{U}$ and a pointwise MLP on row $\mathbf{u}_h \in \mathbb{R}^{d_y + 2d_c}$ each produce a $d_y$-dimensional correction. Two successive convolutions of widths $5$ and $3$ give the head a fixed radius of three steps.

We vary only the gate radius $r \in \{0, 3\}$. The neighborhood $\mathcal{N}_r(h)$ contains all forecast steps $j$ with $|j - h| \le r$. The target gate $g_h^{(r)} \in [0, 1)$ takes the maximum of the local gates $g_j \in [0, 1)$ in this neighborhood. It scales the correction to row $h$ of $\mathbf{Y}^-$, taking the prior state $\mathbf{y}_h^- \in \mathbb{R}^{d_y}$ to the revised state $\mathbf{y}_h^+ \in \mathbb{R}^{d_y}$.
\begin{equation}
\begin{aligned}
g_j &= m_j\bigl(1 - \exp(-5 \max_{\ell} k_{j,\ell})\bigr), \\
g_h^{(r)} &= \max_{j \in \mathcal{N}_r(h)} g_j, \\
\mathbf{y}_h^+ &= \mathbf{y}_h^- + g_h^{(r)}\bigl[\mathrm{Conv1D}(\mathbf{U})_h + \mathrm{MLP}(\mathbf{u}_h)\bigr].
\end{aligned}
\label{eq:rf_gate}
\end{equation}
The same frozen target decoder maps the revised states $\mathbf{Y}^+ \in \mathbb{R}^{H \times d_y}$ to the revised forecast $\widehat{\mathbf{y}}^+ \in \mathbb{R}^H$.

\textbf{Missing forecasts.}
If the noon weather forecast is missing, Equation~\eqref{eq:cov_update} preserves the noon weather prior. The same-step gate ($r = 0$) also blocks revisions to the noon power state. With $r = 3$, nearby forecasts can still revise that state. An entirely missing neighborhood gives $\mathbf{y}_h^+ = \mathbf{y}_h^-$, and a full outage guarantees $\widehat{\mathbf{y}}^+ = \widehat{\mathbf{y}}^-$ (Corollary~\ref{cor:fallback}).

Under independent missingness at rate $p$, a missing interior step has an available neighbor with probability $1 - p^{2r}$. If forecasts end $L$ steps early, only a fraction $\min(r, L)/L$ of missing steps lie within reach (Proposition~\ref{prop:rf_coverage}). At $r = 3$, this gives $98.4\%$ coverage for random gaps at $p = 0.5$ and $1.7\%$ for a trailing gap of $L = 180$ steps.

\textbf{Training.}
We train and freeze both autoencoders, then train the dynamics, gain networks, and revision head on clean, jittered, drifted, and missing forecasts. Clean future encodings supervise the prior and updated states. On MMSP \citep{ma2024fusionsf}, a visual gate uses past satellite images to refine the target history before joint prediction. Appendix~\ref{app:details} details training and inference (Table~\ref{tab:stage2_schedules} and Algorithm~\ref{alg:miro}).

\section{Experiments}
\label{sec:exp}

\textbf{Benchmarks and protocol.}
We evaluate \miro{} on 12 numerical benchmarks with future covariates \citep{zhu2026worldts,qiu2026dag} (two horizons each, 24 tasks) spanning electricity markets (NP, PJM, BE, FR, DE), multi-source power (Energy), wind power (Sdwpfm1/m2, Sdwpfh1/h2), and hydro reservoirs (Colbun, Rapel), alongside 10 MMSP solar plants \citep{ma2024fusionsf} combining historical satellite imagery with archived weather forecasts. Numerical comparisons cover WorldTS, KITE, DAG, GCGNet, CrossLinear, TimeXer, Amplifier \citep{fei2025amplifier}, TimeKAN \citep{huang2025timekan}, and DUET \citep{qiu2025duet} (Table~\ref{tab:num_clean}), alongside TiDE (Appendix~\ref{app:exp_partial}). Solar comparisons span multimodal, specialized, pretrained, and UniCA-adapted models \citep{han2026unica} (including DeepAR, \citealp{salinas2020deepar}; Moirai, \citealp{woo2024moirai}; and TimesFM, \citealp{das2024timesfm}; Section~\ref{sec:rq5}).

Controlled ablations, missing-forecast benchmarks, MMSP solar, and 12 of the 24 numerical tasks (one horizon per dataset; Appendix Table~\ref{tab:wilcoxon_3seed}) average over three random seeds; the remaining 12 numerical tasks use one seed, and single-seed tables are marked directly. Across these benchmarks, the five electricity markets provide day-ahead forecasts, the four wind benchmarks use ERA5 reanalysis \citep{hersbach2020era5}, Energy and the hydro reservoirs use measured covariates, and MMSP provides archived NWP aligned by valid timestamp; operational release timestamps are unavailable for the $H{=}360$ electricity and archived solar forecasts (Appendix Table~\ref{tab:datasets_unified}). Table~\ref{tab:num_clean} compares published baselines, Table~\ref{tab:num_stress} reruns baselines on identical windows, and Section~\ref{sec:rq3} compares same-step checking against checking within 3 steps.

\begin{table*}[t]
\centering
\caption{\textbf{Clean full-horizon forecasting across 12 numerical benchmarks (published baselines).} Two-horizon mean MSE and MAE ($\downarrow$; $H{\in}\{24,360\}$, $^*$hydro $\{10,30\}$). Best in \best{red bold}, second-best in \second{blue underlined}.}
\label{tab:num_clean}
\vspace{4pt}
\footnotesize
\setlength{\tabcolsep}{1.75pt}
\renewcommand{\arraystretch}{1.18}
\resizebox{\textwidth}{!}{%
\begin{tabular}{@{}l *{20}{c}@{}}
\toprule
Models & \multicolumn{2}{c}{\begin{tabular}[c]{@{}c@{}}\textbf{\miro{}}\\\scriptsize\color{black!65}Ours\end{tabular}} & \multicolumn{2}{c}{\begin{tabular}[c]{@{}c@{}}WorldTS\\\scriptsize\color{black!55}arXiv'26\end{tabular}} & \multicolumn{2}{c}{\begin{tabular}[c]{@{}c@{}}KITE\\\scriptsize\color{black!55}ICML'26\end{tabular}} & \multicolumn{2}{c}{\begin{tabular}[c]{@{}c@{}}DAG\\\scriptsize\color{black!55}ICML'26\end{tabular}} & \multicolumn{2}{c}{\begin{tabular}[c]{@{}c@{}}GCGNet\\\scriptsize\color{black!55}ICLR'26\end{tabular}} & \multicolumn{2}{c}{\begin{tabular}[c]{@{}c@{}}CrossLinear\\\scriptsize\color{black!55}KDD'25\end{tabular}} & \multicolumn{2}{c}{\begin{tabular}[c]{@{}c@{}}Amplifier\\\scriptsize\color{black!55}AAAI'25\end{tabular}} & \multicolumn{2}{c}{\begin{tabular}[c]{@{}c@{}}TimeKAN\\\scriptsize\color{black!55}ICLR'25\end{tabular}} & \multicolumn{2}{c}{\begin{tabular}[c]{@{}c@{}}DUET\\\scriptsize\color{black!55}KDD'25\end{tabular}} & \multicolumn{2}{c}{\begin{tabular}[c]{@{}c@{}}TimeXer\\\scriptsize\color{black!55}NeurIPS'24\end{tabular}} \\
\cmidrule(lr){2-3}\cmidrule(lr){4-5}\cmidrule(lr){6-7}\cmidrule(lr){8-9}\cmidrule(lr){10-11}\cmidrule(lr){12-13}\cmidrule(lr){14-15}\cmidrule(lr){16-17}\cmidrule(lr){18-19}\cmidrule(lr){20-21}
Metrics & MSE & MAE & MSE & MAE & MSE & MAE & MSE & MAE & MSE & MAE & MSE & MAE & MSE & MAE & MSE & MAE & MSE & MAE & MSE & MAE \\
\midrule
NP      & \best{0.286} & \best{0.299} & \second{0.297} & \second{0.319} & 0.325 & 0.323 & 0.362 & 0.344 & 0.370 & 0.348 & 0.371 & 0.387 & 0.420 & 0.418 & 0.405 & 0.419 & 0.411 & 0.407 & 0.418 & 0.371 \\
PJM     & \second{0.088} & \best{0.174} & \best{0.087} & \second{0.178} & 0.096 & \second{0.178} & 0.093 & 0.180 & 0.095 & 0.187 & 0.112 & 0.223 & 0.137 & 0.246 & 0.139 & 0.262 & 0.102 & 0.197 & 0.108 & 0.198 \\
BE      & \best{0.376} & \best{0.252} & \second{0.393} & \second{0.260} & 0.427 & 0.286 & 0.423 & 0.279 & 0.431 & 0.294 & 0.479 & 0.337 & 0.559 & 0.413 & 0.548 & 0.407 & 0.514 & 0.354 & 0.452 & 0.290 \\
FR      & \best{0.349} & \best{0.194} & \second{0.384} & \second{0.210} & 0.387 & 0.225 & 0.414 & 0.219 & 0.415 & 0.234 & 0.482 & 0.298 & 0.554 & 0.408 & 0.547 & 0.374 & 0.495 & 0.327 & 0.427 & 0.241 \\
DE      & \best{0.308} & \best{0.330} & \second{0.340} & \second{0.353} & 0.350 & 0.370 & 0.370 & 0.370 & 0.401 & 0.389 & 0.485 & 0.452 & 0.473 & 0.441 & 0.473 & 0.445 & 0.482 & 0.430 & 0.475 & 0.418 \\
Energy  & \best{0.075} & \best{0.209} & \second{0.091} & \second{0.226} & 0.111 & 0.257 & 0.124 & 0.267 & 0.131 & 0.277 & 0.239 & 0.401 & 0.233 & 0.389 & 0.218 & 0.381 & 0.203 & 0.367 & 0.163 & 0.315 \\
Sdwpfm1 & \best{0.329} & \best{0.384} & \second{0.391} & \second{0.412} & 0.417 & 0.451 & 0.423 & 0.461 & 0.424 & 0.457 & 0.426 & 0.502 & 0.437 & 0.490 & 0.447 & 0.534 & 0.599 & 0.570 & 0.701 & 0.609 \\
Sdwpfm2 & \best{0.356} & \best{0.404} & \second{0.446} & \second{0.450} & 0.475 & 0.483 & 0.477 & 0.485 & 0.475 & 0.486 & 0.533 & 0.573 & 0.491 & 0.512 & 0.497 & 0.564 & 0.514 & 0.490 & 0.803 & 0.653 \\
Sdwpfh1 & \best{0.359} & \best{0.412} & \second{0.376} & \second{0.431} & 0.441 & 0.491 & 0.448 & 0.486 & 0.450 & 0.500 & 0.557 & 0.593 & 0.537 & 0.598 & 0.577 & 0.638 & 0.539 & 0.516 & 0.746 & 0.643 \\
Sdwpfh2 & \second{0.432} & \best{0.446} & \best{0.419} & \second{0.461} & 0.500 & 0.526 & 0.523 & 0.530 & 0.520 & 0.536 & 0.538 & 0.574 & 0.521 & 0.581 & 0.647 & 0.672 & 0.647 & 0.566 & 0.891 & 0.719 \\
Colbun$^*$ & \best{0.068} & \best{0.132} & \second{0.088} & \second{0.146} & \second{0.088} & 0.172 & 0.098 & 0.154 & 0.107 & 0.175 & 0.126 & 0.195 & 0.173 & 0.246 & 0.128 & 0.175 & 0.198 & 0.266 & 0.145 & 0.235 \\
Rapel$^*$  & 0.261 & \second{0.268} & \best{0.228} & \best{0.259} & 0.244 & 0.294 & \second{0.230} & 0.305 & 0.306 & 0.307 & 0.252 & 0.313 & 0.257 & 0.321 & 0.249 & 0.311 & 0.269 & 0.326 & 0.344 & 0.362 \\
\midrule
Mean (24) & \best{0.274} & \best{0.292} & \second{0.295} & \second{0.309} & 0.322 & 0.338 & 0.332 & 0.340 & 0.344 & 0.349 & 0.383 & 0.404 & 0.399 & 0.422 & 0.406 & 0.432 & 0.414 & 0.401 & 0.473 & 0.421 \\
$1^{\mathrm{st}}$ Count & \best{9} & \best{11} & \second{3} & \second{1} & 0 & 0 & 0 & 0 & 0 & 0 & 0 & 0 & 0 & 0 & 0 & 0 & 0 & 0 & 0 & 0 \\
\bottomrule
\end{tabular}}
\end{table*}

\subsection{RQ1: How accurate is Miro with complete external forecasts?}
\label{sec:rq1}

On identical test windows (Table~\ref{tab:num_stress}), \miro{} lowers average clean MSE over WorldTS from $0.291$ to $0.274$ ($-5.8\%$), and it attains the lowest MSE on 9 of 12 datasets against published baselines in Table~\ref{tab:num_clean}. Gains vary across domains, with clear improvements on wind power (such as Sdwpfm2) and European electricity markets, whereas daily reservoir water level on Rapel closely tracks low-dimensional inflow and favors direct conditioning. Section~\ref{sec:rq4} tests whether access to predicted covariates improves revision accuracy when the prior is held fixed.

\subsection{RQ2: What happens when external forecasts degrade?}
\label{sec:rq2}

\begin{table}[t]
\centering
\caption{\textbf{Mean target MSE ($\downarrow$) across forecast conditions (matched reruns).} Averages over all 24 numerical tasks on identical test windows (Appendix Tables~\ref{tab:full24_clean_j03}--\ref{tab:full24_stress}). MixNoise trains WorldTS under \miro{}'s corruption schedule; \emph{Outage (mean)} fills historical means, whereas explicit $m{=}0$ outage returns \miro{}'s prior at $0.494$ (best in \best{red bold}, second-best in \second{blue underlined}).}
\label{tab:num_stress}
\vspace{4pt}
\footnotesize
\setlength{\tabcolsep}{0pt}
\renewcommand{\arraystretch}{1.24}
\begin{tabular*}{\columnwidth}{@{\extracolsep{\fill}}lccc@{}}
\toprule
Forecast condition & \textbf{\miro{}} & WorldTS & MixNoise \\
\midrule
Clean                  & \best{0.274} & \second{0.291} & 0.310 \\
Jitter ($\sigma{=}0.3$) & \best{0.290} & 0.419 & \second{0.352} \\
Jitter ($\sigma{=}0.5$) & \best{0.298} & 0.506 & \second{0.372} \\
AR(1) Drift            & \best{0.346} & 0.455 & \second{0.374} \\
Outage (mean)          & \best{0.505} & 0.802 & \second{0.522} \\
\bottomrule
\end{tabular*}
\end{table}

When external forecasts degrade, static direct conditioning deteriorates rapidly, whereas \miro{} damps high-frequency jitter far better than smooth drift (Table~\ref{tab:num_stress}). Relative to MixNoise, \miro{} cuts mean MSE by $19.8\%$ under strong Gaussian jitter ($\sigma{=}0.5$, $0.298$ vs.\ $0.372$; Appendix Figure~\ref{fig:app_24task_backbones}a) and by $7.6\%$ under smooth AR(1) drift ($\rho{=}0.92$, $0.346$ vs.\ $0.374$). Temporal roughness separates high-frequency jitter readily, whereas slow correlated drift stays smooth and resembles genuine shifts in the forecast. Per-task breakdowns, including the prefiltered control NoPrior and Sdwpfh2 (where MixNoise averages lower two-horizon drift error, $0.518$ vs.\ $0.549$), appear in Appendix Table~\ref{tab:full24_stress}.

Complete outages further separate explicit masking from historical mean fill: \emph{Outage (mean)} leaves \miro{} at $0.505$ vs.\ $0.522$ for MixNoise and $0.802$ for WorldTS, whereas explicit $m{=}0$ outage returns \miro{}'s prior identically at $0.494$ (Appendix~\ref{app:exp_shared_prior}). Cross-seed variance stays tight (Appendix Table~\ref{tab:wilcoxon_3seed}), and under out-of-distribution jitter up to $\sigma{=}2.0$, \miro{} remains ahead of both baselines as the forecast scale grows and the gain contracts (Appendix~\ref{app:bench}, Figure~\ref{fig:app_ood}).

\subsection{RQ3: Which gaps can nearby external forecasts help bridge?}
\label{sec:rq3}

\begin{table*}[t]
\centering
\caption{\textbf{Missing-forecast target accuracy and missing-step covariate MSE ($\downarrow$) across 13 tasks.} Free+Aux uses unconstrained covariate fusion with auxiliary $\mathbf{C}^+$ supervision; target columns average three missingness rates, and the rightmost column reports missing-step covariate MSE at $50\%$ random gaps (\best{red bold}: lower target MSE within each model family and lowest covariate MSE).}
\label{tab:partial_main}
\vspace{4pt}
\footnotesize
\setlength{\tabcolsep}{5.0pt}
\renewcommand{\arraystretch}{1.24}
\begin{tabularx}{\textwidth}{@{}>{\raggedright\arraybackslash}X l ccc c@{}}
\toprule
 & & \multicolumn{3}{c}{Target MSE $\downarrow$} & Covariate MSE $\downarrow$ \\
\cmidrule(lr){3-5}\cmidrule(l){6-6}
Model & Forecasts checked & Random gaps (all 13) & Early end (all 13) & Random gaps (held-out 8) & Missing-step cov.\ MSE (13) \\
\midrule
Free+Aux & Same step      & 0.393 & \best{0.406} & 0.427 & 1.858 \\
Free+Aux & Within 3 steps & \best{0.336} & \best{0.406} & \best{0.361} & 1.858 \\
\midrule
\miro{} & Same step       & 0.391 & 0.406 & 0.426 & 1.649 \\
\textbf{\miro{}} & Within 3 steps & \best{0.334} & \best{0.404} & \best{0.361} & \best{1.648} \\
\bottomrule
\end{tabularx}
\end{table*}

\begin{figure*}[t]
\centering
\includegraphics[width=\textwidth]{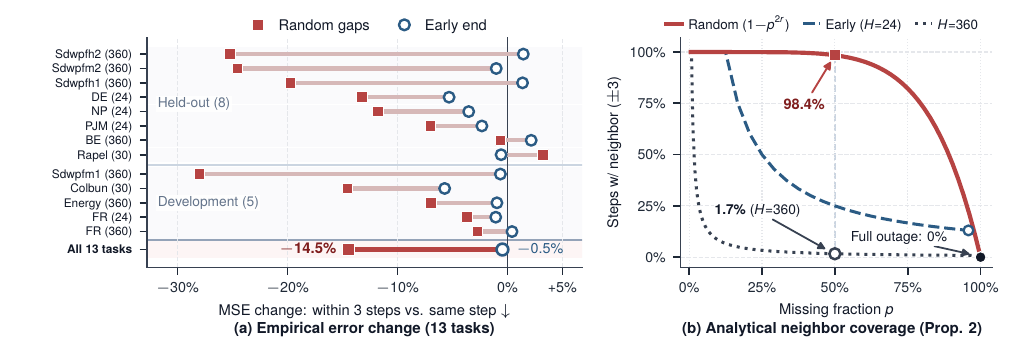}
\caption{\textbf{Empirical error change and analytical neighbor coverage under missing forecasts.} \textbf{(a)}~Empirical MSE change from checking external forecasts within 3 steps vs.\ the same step across 13 tasks (8 held-out, 5 development). \textbf{(b)}~Analytical fraction of missing steps with an observed neighbor within $\pm 3$ steps (full outage $0\%$; Proposition~\ref{prop:rf_coverage}).}
\label{fig:partial_gaps}
\end{figure*}

Matching the $98.4\%$ vs.\ $1.7\%$ neighbor reach analyzed in Section~\ref{sec:revise_target}, checking external forecasts within 3 steps sharply reduces random-gap error while barely affecting early end (Table~\ref{tab:partial_main}, Figure~\ref{fig:partial_gaps}). Across all 13 tasks, nearby checking cuts \miro{}'s random-gap MSE by $14.5\%$ ($0.391 \to 0.334$) and by $15.1\%$ on the eight held-out tasks ($0.426 \to 0.361$, matching Free+Aux's $0.427 \to 0.361$) without hurting clean accuracy ($0.261$). Under early end, average improvement shrinks to $0.5\%$ because long trailing blocks leave most missing steps beyond $\pm 3$ steps.

Step-wise covariate anchoring serves a different role from neighborhood target gating (Appendix Tables~\ref{tab:partial_horizon}--\ref{tab:ablation_centered}). A global scalar mask matches held-out random-gap accuracy ($0.361$), but step-wise anchoring prevents long-tail error spikes: on Energy ($H{=}360$) with a $75\%$ early-end block, it cuts MSE from $0.249$ to $0.180$ while preserving exact deep-gap latent fallback (Appendix Corollary~\ref{cor:fallback}b). Across all 13 tasks, \miro{} matches Free+Aux on target error ($0.334$ vs.\ $0.336$) and keeps missing-step covariates cleaner ($1.648$ vs.\ $1.858$; Proposition~\ref{prop:missing_lead_gap}). Compared with centered zero-discrepancy heads (Appendix Table~\ref{tab:ablation_centered}), \miro{} within 3 steps leads under random gaps, whereas an ungated centered head edges it slightly under early end where few nearby observations remain.

\begin{table*}[t]
\centering
\caption{\textbf{Controlled tests of predicted-covariate value (A) and fusion structure (B) (MSE $\downarrow$).} \textbf{A:}~Frozen-prior $2{\times}2$ factorial using equal-capacity open heads ($m{=}1$, distinct from $m{=}0$ outage); interactions use unrounded means, and FR ($H{=}24$) is shared across both averages (full breakdown in Appendix Table~\ref{tab:factorial_2x2}). \textbf{B:}~End-to-end free fusion (without or with $+0.200$ $\mathbf{C}^+$ loss; shared predicted-covariate loss) vs.\ \miro{} across five tasks (\best{red bold}: best per pair in A and best per column in B; \second{blue underlined}: second-best covariate).}
\label{tab:attribution}
\vspace{4pt}
\footnotesize
\setlength{\tabcolsep}{4.0pt}
\renewcommand{\arraystretch}{1.22}
\begin{tabularx}{\textwidth}{@{}>{\raggedright\arraybackslash}X c cc cc r@{}}
\toprule
 & & \multicolumn{2}{c}{Zeroed forecast slot ($\mathbf{O}_{\mathrm{slot}}{=}\mathbf{0}$)} & \multicolumn{2}{c}{External forecast ($\mathbf{O}$)} & \\
\cmidrule(lr){3-4}\cmidrule(lr){5-6}
\textbf{A. Frozen-prior $2{\times}2$ target MSE} & $H$ & Without $\mathbf{C}^-$ & With $\mathbf{C}^-$ & Without $\mathbf{C}^-$ & With $\mathbf{C}^-$ & Interaction $\uparrow$ \\
\midrule
Colbun  & 30  & 0.181 & \best{0.178} & \best{0.098} & \best{0.098} & $-0.0025$ \\
Energy  & 360 & \best{0.208} & 0.215 & 0.134 & \best{0.112} & $+0.0285$ \\
FR      & 24  & 0.313 & \best{0.308} & 0.285 & \best{0.277} & $+0.0036$ \\
FR      & 360 & \best{0.514} & 0.518 & 0.478 & \best{0.437} & $+0.0441$ \\
Sdwpfm1 & 360 & \best{0.871} & 0.885 & 0.361 & \best{0.350} & $+0.0256$ \\
\midrule
Cross-domain mean (5 tasks) & -- & \best{0.417} & 0.421 & 0.271 & \best{0.255} & $\mathbf{+0.0198}$ \\
Day-ahead markets (5 markets) & 24 & 0.275 & \best{0.273} & 0.226 & \best{0.222} & $\mathbf{+0.0021}$ \\
\bottomrule
\end{tabularx}\par\vspace{8pt}
\begin{tabularx}{\textwidth}{@{}>{\raggedright\arraybackslash}X cccc cc@{}}
\toprule
 & \multicolumn{4}{c}{Target MSE $\downarrow$} & \multicolumn{2}{c@{}}{Covariate MSE $\downarrow$} \\
\cmidrule(lr){2-5}\cmidrule(l){6-7}
\textbf{B. End-to-end fusion} \textit{(5 tasks)} & Clean & Jitter 0.5 & AR(1) Drift & Outage ($m{=}0$) & Jitter 0.5 & AR(1) Drift \\
\midrule
External forecast (before update) & -- & -- & -- & -- & \second{0.124} & 0.183 \\
Free (no $\mathbf{C}^+$ loss)              & 0.244 & 0.259 & 0.289 & 0.433 & 1.133 & 1.173 \\
Free+Aux ($+\mathbf{C}^+$ loss)            & \best{0.240} & \best{0.255} & \best{0.286} & 0.434 & 0.125 & \second{0.149} \\
\textbf{\miro{}}                  & 0.243 & 0.257 & 0.297 & \best{0.428} & \best{0.113} & \best{0.136} \\
\bottomrule
\end{tabularx}
\end{table*}

\begin{figure*}[t]
\centering
\includegraphics[width=\textwidth]{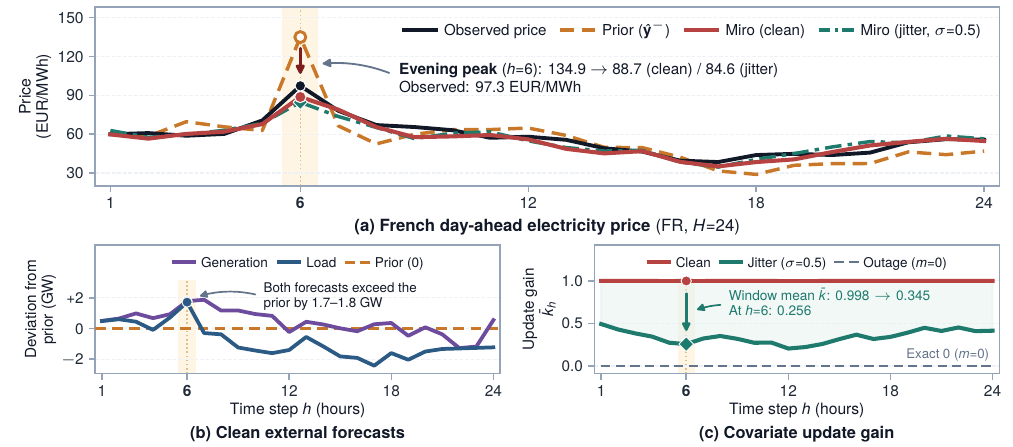}
\caption{\textbf{Revising a day-ahead electricity price forecast.} \textbf{(a)}~\miro{} corrects an overestimated evening peak under both clean and jittered external forecasts. \textbf{(b)}~Load and generation forecasts relative to \miro{}'s predicted covariates. \textbf{(c)}~The channel-mean update gain ($\bar{k}_h$, window mean $\bar{k}$) decreases under synthetic jitter and vanishes during outages ($m{=}0$).}
\label{fig:fr_case}
\end{figure*}

\subsection{RQ4: Do predicted covariates still help once an external forecast arrives?}
\label{sec:rq4}

\begin{table*}[t]
\centering
\caption{\textbf{Multi-site solar forecasting on MMSP.} Causal nMSE and nMAE ($\downarrow$, 10 sites, $H{=}24$) on archived weather (+CH: UniCA homogenizer; baselines follow \citealp{han2026unica,zhu2026worldts}; best in \best{red bold}, second-best in \second{blue underlined}).}
\label{tab:mmsp_clean}
\vspace{2pt}
\footnotesize
\setlength{\tabcolsep}{0pt}
\renewcommand{\arraystretch}{1.15}
\begin{tabular*}{\textwidth}{@{\extracolsep{\fill}}llcc@{\hspace{24pt}}llcc@{}}
\toprule
Group & Model & nMSE $\downarrow$ & nMAE $\downarrow$ & Group & Model & nMSE $\downarrow$ & nMAE $\downarrow$ \\
\midrule
\textbf{Ours} & \textbf{\miro{}} & \best{0.056} & \best{0.167} & Specialized & TiDE & 0.297 & 0.438 \\
Multimodal & WorldTS & \second{0.061} & 0.171 & Specialized & PatchTST & 0.662 & 0.682 \\
Multimodal & MM-TSF & 0.090 & 0.200 & Pretrained & TTM-R2 & 0.095 & 0.263 \\
Multimodal & FusionSF & 0.478 & 0.566 & Pretrained & Moirai & 0.206 & 0.378 \\
Specialized & TFT (+CH) & 0.067 & \second{0.168} & Pretrained & PFN-TS & 0.633 & 0.711 \\
Specialized & TFT & 0.067 & 0.177 & UniCA-Adapted & Chronos-Bolt & 0.090 & 0.193 \\
Specialized & DeepAR & 0.097 & 0.216 & UniCA-Adapted & TimesFM & 0.098 & 0.229 \\
Specialized & N-BEATSx & 0.107 & 0.219 & UniCA-Adapted & Time-MoE & 0.653 & 0.765 \\
\bottomrule
\end{tabular*}
\end{table*}

\textbf{Why predict what is already given? (Table~\ref{tab:attribution}A).}
To separate explicit covariate prediction from prior quality and head capacity, we freeze a shared prior and train four equal-capacity open heads varying access to $\mathbf{C}^-$ and $\mathbf{O}$ (Table~\ref{tab:attribution}A). When external forecasts arrive, reading $\mathbf{C}^-$ lowers five-task target MSE from $0.271$ to $0.255$; when the external forecast slot is zeroed after encoding, reading $\mathbf{C}^-$ offers no average gain ($0.417 \to 0.421$), yielding a positive interaction of $+0.0198$. Under stress tests, clean-trained heads reverse on unseen noise, whereas corruption-aware training preserves positive mean interaction across jitter and drift (Appendix Table~\ref{tab:factorial_2x2}; fixed-weight input substitutions appear in Appendix~\ref{app:exp_shared_prior}). On average, predicted covariates help primarily when the revision head can compare them against an incoming external forecast.

\textbf{When does the internal reference matter? (Table~\ref{tab:attribution}A).}
This forecast-conditional gain varies strongly across settings. On the five day-ahead electricity markets at $H{=}24$, full \miro{} lowers clean MSE by $12.3\%$ over WorldTS on matched reruns, yet the frozen-prior interaction is small ($+0.0021$). Extending the factorial to all seven remaining $H{=}360$ tasks reveals much stronger interaction at longer horizons. Across the same five electricity markets, mean interaction rises from $+0.0021$ at $H{=}24$ to $+0.0215$ at $H{=}360$ (higher in every market except DE), and retaining $\mathbf{C}^-$ lowers target MSE with external forecasts in all five markets. Across all ten $H{=}360$ tasks, interaction averages $+0.0203$ and is positive on eight tasks (with DE and Sdwpfh1 negative). Target MSE with external forecasts also improves on eight of ten tasks, whereas the two smaller hourly wind series (Sdwpfh1 and Sdwpfh2) show higher error and larger seed variance (Appendix Table~\ref{tab:factorial_2x2}). Because horizon, lookback length, patch configuration, and covariate provenance vary together across these benchmarks, isolating what drives this gap remains open.

\textbf{How should internal and external forecasts be combined? (Table~\ref{tab:attribution}B).}
All three models in Table~\ref{tab:attribution}B retain $\mathbf{C}^-$ alongside $\mathbf{O}$ in the same joint world model, letting us compare fusion designs and state supervision. Under strong jitter, all three achieve similar target MSE ($0.255$--$0.259$), yet their internal covariate states differ sharply (Appendix Table~\ref{tab:cpost_study}A). Without $\mathbf{C}^+$ supervision, Free decodes covariates poorly, and directly substituting clean encodings $\mathbf{C}^*$ degrades target MSE on all five tasks ($0.259 \to 0.352$, returning to $0.256$ only when scaled by Free's noisy gate). Adding $\mathbf{C}^+$ supervision aligns intermediate states so clean-state replacement improves all five tasks for Free+Aux ($0.239$) and for \miro{} under paired $(\mathbf{C}^*, \mathbf{C}^*{-}\mathbf{C}^-)$ edits ($0.237$, compared with $0.260$ when replacing $\mathbf{C}^+$ alone). Prior-anchored updating further yields cleaner noisy covariates ($0.113$ vs.\ $0.125$ under jitter), a stronger outage prior ($0.428$ vs.\ $0.434$), and directly decodable outage states ($\mathbf{C}^+{\equiv}\mathbf{C}^-$), while Free+Aux retains slightly lower average target error on complete inputs (Appendix Table~\ref{tab:cpost_study}B).

\textbf{Does the revision head rely on $\Delta\mathbf{C}$ as well as $\mathbf{C}^+$?}
Section~\ref{sec:revise_target} passes both $\mathbf{C}^+$ and $\Delta\mathbf{C}$ so the prior remains recoverable via $\mathbf{C}^- = \mathbf{C}^+ - \Delta\mathbf{C}$. We examine this relationship through an offline intervention holding trained weights and target gates fixed (Appendix~\ref{app:exp_cpost}). Under AR(1) drift, replacing only $\mathbf{C}^+$ with the clean encoding $\mathbf{C}^*$ raises five-task target MSE from $0.297$ to $0.314$ (driven primarily by high-dimensional wind), whereas recomputing the paired shift $\mathbf{C}^*{-}\mathbf{C}^-$ from the same prior lowers target MSE to $0.237$. Because the paired edit outperforms the state-only edit on all five tasks (with jitter showing the same pattern in Appendix~\ref{app:exp_cpost}), the revision head appears sensitive to a consistent updated state and shift.

\textbf{Revising an evening price peak (Figure~\ref{fig:fr_case}).}
Figure~\ref{fig:fr_case} traces \miro{}'s predict--update revision on a French day-ahead electricity price window. From history alone, \miro{} expects an inflated evening peak of $134.9$\,EUR/MWh at $h{=}6$. When arriving load and generation forecasts exceed the prior expectation by $1.7$--$1.8$\,GW, \miro{} revises the clean forecast downward to $88.7$\,EUR/MWh, much closer to the observed $97.3$\,EUR/MWh. Under Gaussian jitter ($\sigma{=}0.5$), the step-$6$ channel-mean gain drops from $0.998$ to $0.256$ (window mean $\bar{k}{=}0.345$), revising the price to $84.6$\,EUR/MWh (within $4.1$\,EUR/MWh of the clean revision; step-wise dynamics, failure cases, and load denoising appear in Appendix Figures~\ref{fig:app_microscope}--\ref{fig:app_denoising}).

\subsection{RQ5: How does Miro perform on real solar weather and other backbones?}
\label{sec:rq5}

\begin{figure}[t]
\centering
\includegraphics[width=\columnwidth]{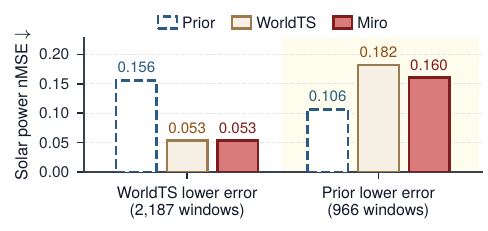}
\caption{\textbf{Ex-post subgroups on high-discrepancy solar windows.} Unperturbed nMSE ($\downarrow$) split \emph{ex post} by whether WorldTS or the prior was more accurate ($\bar{k}{=}0.999$ in both).}
\label{fig:mech}
\end{figure}

\textbf{Real solar weather and the reliability boundary.}
On the 10 MMSP solar plants with archived weather (Table~\ref{tab:mmsp_clean}), \miro{} leads all four baseline groups at $0.056$ nMSE and $0.167$ nMAE (vs.\ $0.061$ published and $0.062$ matched-rerun WorldTS; Appendix~\ref{app:exp_solar_split}), cutting top-quartile discrepancy error by $38.9\%$ over its prior ($0.141 \to 0.086$). Figure~\ref{fig:motivation} shows how the same weather forecast calls for opposite revisions depending on the prior; archived solar forecasts raise the harder converse question of whether the model can tell in advance when revising the prior will help. Splitting high-discrepancy windows \emph{ex post} by realized power error exposes this boundary directly (Figure~\ref{fig:mech}): where WorldTS beats the prior, revision lowers nMSE sharply from $0.156$ to $0.053$ (matching WorldTS); where the prior is at least as accurate as WorldTS, revision increases nMSE from $0.106$ to $0.160$ (still below WorldTS at $0.182$). Despite these opposite changes in power error, the mean update gain rounds to $\bar{k}{=}0.999$ in both subgroups. Retaining $\mathbf{C}^-$ therefore measures how far weather shifts expectation (Figure~\ref{fig:motivation}), whereas judging whether a smooth shift helps power remains harder.

\textbf{Solar noise and controlled weather gaps.}
Under 15-channel meteorological jitter, the update gain contracts across all 10 plants ($\bar{k}: 0.999 \to 0.953$), cutting nMSE over MixNoise by $11.8\%$ overall and $15.7\%$ on discrepancy-matched pairs (Appendix Table~\ref{tab:mmsp_stress_matched}, Figure~\ref{fig:app_solar_10sites}a). Under controlled weather gaps, checking external forecasts within 3 steps lowers random-gap nMSE by $5.4\%$ zero-shot and $8.1\%$ with partial-weather training ($-33.8\%$ vs.\ partial-trained MixNoise; Appendix Table~\ref{tab:mmsp_partial}, Figure~\ref{fig:app_solar_10sites}b).

\textbf{Backbones, efficiency, and module ablations.}
Across five dynamics backbones \citep{nie2023patchtst,zeng2023dlinear,liu2024itransformer,luo2024moderntcn,wang2024timemixer} on eight numerical tasks (Appendix Table~\ref{tab:backbones}, Figure~\ref{fig:app_24task_backbones}b), \miro{} improves over standard and noise-trained baselines in every architecture and condition, lowering clean MSE by $10.8\%$ and jitter MSE by $14.7\%$ over MixNoise. Revision adds $0.09$--$0.20\text{M}$ parameters and about $1.9\%$ average inference latency on numerical tasks while running slightly faster than WorldTS on solar (Appendix Table~\ref{tab:runtime_lomo}A). Module ablations confirm that omitting the internal prior path (NoPrior), collapsing the dual revision head, or dropping the innovation $\mathbf{e}$ or smoothing weaken accuracy and noise damping most (Appendix Table~\ref{tab:runtime_lomo}B, Figure~\ref{fig:app_sens}).

\section{Conclusion}
\label{sec:conclusion}

Even when an external weather or load forecast is accurate, how a world model should revise its target prediction depends on what it first expected. \miro{} brings this predict--update view into future covariate space, retaining internal covariate predictions as a recoverable reference alongside the updated state and shift while decoupling local covariate anchoring from a multi-step target gate. Controlled experiments show that predicted covariates remain useful once external forecasts arrive, paired state-and-shift updates support coherent revision, and nearby observations help bridge random gaps far better than early end. Yet on archived solar weather, the update gain stays near one whether revision helps or hurts power accuracy. Measuring how far a forecast departs from expectation is now explicit, whereas anticipating before the outcome whether a smooth departure will improve accuracy remains open.

\section*{AI Use Statement}
We used generative AI tools to help draft and revise portions of the abstract and manuscript, organize the presentation of controlled comparisons, and discuss the interpretation of experimental results. We also used these tools to assist with LaTeX formatting, figure scripts, formal-proof scripts, and consistency checks on code and tables. The authors directed all research decisions, reviewed and edited the resulting text, and verified all claims, derivations, code artifacts, and reported numbers against the experimental records.

\section*{Impact Statement}
Reliable assimilation of external forecast covariates directly supports power-grid dispatch, renewable scheduling, and hydro-resource planning. When external forecasts are explicitly marked unavailable ($m{=}0$), \miro{} returns its prior forecast unchanged; however, available yet inaccurate external forecasts can still degrade target accuracy. Operational deployments should therefore validate revision benefits against live external forecasts and realized outcomes.

\bibliography{miro}
\bibliographystyle{icml2027}

\newpage
\appendix
\onecolumn
\renewcommand{\topfraction}{0.92}
\renewcommand{\bottomfraction}{0.85}
\renewcommand{\textfraction}{0.05}
\renewcommand{\floatpagefraction}{0.80}
\setcounter{topnumber}{4}
\setcounter{bottomnumber}{3}
\setcounter{totalnumber}{6}
\makeatletter
\setlength{\@fptop}{0pt}
\setlength{\@fpsep}{14pt}
\setlength{\@fpbot}{0pt plus 1fil}
\makeatother

\newtcolorbox[use counter=proposition]{propbox}[2]{%
  unbreakable,
  colback=boxbg!55!white, colframe=boxnavy!75!white,
  leftrule=2.6pt, rightrule=0.35pt, toprule=0.35pt, bottomrule=0.35pt,
  arc=1.5pt, left=9pt, right=9pt, top=6pt, bottom=6pt,
  before skip=9pt, after skip=7pt,
  label=#2,
  before upper={\noindent\textbf{\textcolor{boxnavy!85!black}{Proposition~\thetcbcounter\ (#1).}}\enspace}}
\newtcolorbox{remarkbox}[1]{%
  unbreakable,
  colback=sumtint!70!white, colframe=boxnavy!55!white,
  leftrule=2.6pt, rightrule=0.35pt, toprule=0.35pt, bottomrule=0.35pt,
  arc=1.5pt, left=9pt, right=9pt, top=6pt, bottom=6pt,
  before skip=9pt, after skip=8pt,
  before upper={\noindent\textbf{\textcolor{boxnavy!85!black}{Remark (#1).}}\enspace}}

\begin{tocbox}
\small
\newcommand{\tocline}[2]{\noindent#1\,\leaders\hbox to 0.55em{\hss.\hss}\hfill\,#2\par}
\tocline{\makebox[1.5em][l]{\textbf{\ref{app:data}}}\textbf{Datasets, Splits, and Covariate Provenance}}{\pageref{app:data}}
\tocline{\makebox[1.5em][l]{\textbf{\ref{app:details}}}\textbf{Model Configuration, Training, and Inference}}{\pageref{app:details}}
\tocline{\makebox[1.5em][l]{\textbf{\ref{app:math}}}\textbf{Analysis of Forecast Revision}}{\pageref{app:math}}
\tocline{\quad\makebox[2.4em][l]{\ref{app:math_fallback}}Outage Fallback, Missing-Step Fidelity, and Neighbor Coverage}{\pageref{app:math_fallback}}
\tocline{\quad\makebox[2.4em][l]{\ref{app:math_contract}}Update-Gain Interpretation and Perturbation Sensitivity}{\pageref{app:math_contract}}
\tocline{\makebox[1.5em][l]{\textbf{\ref{app:bench}}}\textbf{Full Numerical Results and Out-of-Distribution Stress}}{\pageref{app:bench}}
\tocline{\makebox[1.5em][l]{\textbf{\ref{app:exp_partial}}}\textbf{Missing Forecasts and Structural Ablations}}{\pageref{app:exp_partial}}
\tocline{\makebox[1.5em][l]{\textbf{\ref{app:attribution}}}\textbf{Controlled Mechanism Ablations}}{\pageref{app:attribution}}
\tocline{\quad\makebox[2.4em][l]{\ref{app:exp_shared_prior}}Post-Encoding $2{\times}2$ Factorial and Fixed-Weight Substitutions}{\pageref{app:exp_shared_prior}}
\tocline{\quad\makebox[2.4em][l]{\ref{app:exp_cpost}}Internal Covariate Semantics, Offline Replacement, and Decomposition}{\pageref{app:exp_cpost}}
\tocline{\makebox[1.5em][l]{\textbf{\ref{app:exp_solar_split}}}\textbf{Real Solar Weather on MMSP}}{\pageref{app:exp_solar_split}}
\tocline{\makebox[1.5em][l]{\textbf{\ref{app:portability}}}\textbf{Backbones, Efficiency, Ablations, and Qualitative Examples}}{\pageref{app:portability}}
\tocline{\quad\makebox[2.4em][l]{\ref{app:limits}}Internal Dynamics, Trajectory Examples, and Scope Notes}{\pageref{app:limits}}
\end{tocbox}

\section{Datasets, Splits, and Covariate Provenance}
\label{app:data}

\textbf{Hardware and shared protocol.}
All experiments run on a single NVIDIA RTX~5090 (Python~3.12, PyTorch~2.12.1), keeping final partial batches, train-only standardization, verified timestamp alignment, and upstream WorldTS chronological splits (Table~\ref{tab:datasets_unified}). Controlled ablations, missing-forecast tables, and MMSP solar results average over three random seeds unless noted otherwise; the 24-task numerical tables pair 12 three-seed tasks (Table~\ref{tab:wilcoxon_3seed}B) with 12 single-seed tasks (48 checkpoints in total), and single-seed diagnostics are marked directly. Perturbation tests use fixed shared seeds ($84201$ for Gaussian jitter; $84202$ for AR(1) drift with $\rho{=}0.92$ and ramp $0.15\to 0.65$).

\textbf{MMSP solar preprocessing.}
Each of the 10 MMSP sites contains $12{,}840$ hourly observations ($T{=}2048, H{=}24$). We apply causal forward-fill and chronological splitting before train-only z-scoring on the training period ($t < 10{,}272$, leaving static latitude and longitude unscaled), reserve an $H$-gapped slice $[11{,}066, 11{,}556)$, and evaluate on $[11{,}556, 12{,}840)$ ($12{,}610$ test windows per seed). Primary stress tests perturb only the 15 meteorological channels out of 17 total NWP inputs (14 active meteorological variables, 1 constant channel, and static coordinates); main checkpoints mask the 16 non-constant channels during training, whereas the controlled weather-gap runs in Table~\ref{tab:mmsp_partial} mask only the 14 active meteorological channels.

\begin{table}[!htb]
\centering
\caption{\textbf{Datasets, chronological splits, covariate provenance, and release-timestamp availability across all 13 benchmarks.} Covers 12 numerical datasets (two horizons each, 24 tasks) and 10-site MMSP solar ($6\%$ validation for early stopping).}
\label{tab:datasets_unified}
\vspace{3pt}
\fontsize{7.4}{8.5}\selectfont
\setlength{\tabcolsep}{3.0pt}
\renewcommand{\arraystretch}{1.08}
\begin{tabularx}{\textwidth}{@{}l l c c c >{\raggedright\arraybackslash}X@{}}
\toprule
Domain & Datasets & Freq.\ / Steps & Exog. & $(T, H)$ / Split & Covariate Source \& Release Timestamp \\
\midrule
Electricity (5) & NP, PJM, BE, FR, DE & 1\,h / 52{,}416 & 2 & \begin{tabular}[c]{@{}c@{}}(168,24), (720,360)\\70/10/20\%\end{tabular} & Day-ahead load/generation forecasts ($T{+}1{:}T{+}H$; $H{=}360$ release timestamp unknown) \\
Multi-Source (1) & Energy & 1\,h / 13{,}064 & 5 & \begin{tabular}[c]{@{}c@{}}(168,24), (720,360)\\70/10/20\%\end{tabular} & Measured other-source generation aligned by timestamp ($T{+}1{:}T{+}H$) \\
Wind Power (4) & Sdwpfm1/2, h1/2 & \begin{tabular}[c]{@{}c@{}}30\,m / 29{,}281\\1\,h / 14{,}641\end{tabular} & 6 & \begin{tabular}[c]{@{}c@{}}(168,24), (720,360)\\70/10/20\%\end{tabular} & ERA5 reanalysis \citep{hersbach2020era5} ($T{+}1{:}T{+}H$; no operational release timestamp) \\
Hydro (2) & Colbun, Rapel & 1\,d / 2{,}958--3{,}366 & 2 & \begin{tabular}[c]{@{}c@{}}(60,10), (180,30)\\70/10/20\%\end{tabular} & Measured daily precipitation and reservoir inflow ($T{+}1{:}T{+}H$) \\
\addlinespace[1.5pt]
Solar (10 sites) & MMSP & 1\,h / 12{,}840 & \begin{tabular}[c]{@{}c@{}}17 NWP\\+ 4 Img.\end{tabular} & \begin{tabular}[c]{@{}c@{}}(2048,24)\\80/10/10\%\end{tabular} & Archived NWP by valid timestamp ($T{+}1{:}T{+}H$; no release timestamp) + past satellite ($1{:}T$) \\
\bottomrule
\end{tabularx}
\end{table}

\FloatBarrier
\section{Model Configuration, Training, and Inference}
\label{app:details}

\textbf{Default module widths.}
Stage-1 causal patch autoencoders $(E_y, D_y)$ and $(E_c, D_c)$ use causal convolutions (prefix $L_p{-}1$, hidden width $w_y d_y$ with $w_y{\in}\{1,2\}$, or $2d_c$) and remain frozen in Stage~2. Mixer $\Phi$ maps $\mathbf{S}{=}[\mathbf{Z}^y_{1:T}, \mathbf{Z}^c_{1:T}]$ via $\mathrm{LayerNorm}\to\min(128, d_y{+}d_c)\to d_y{+}d_c$ ($96$ on MMSP) before backbone $F$. The prefilter maps $6d_x\to 32\to 16$ ($\mathbf{r}_{\mathrm{rel}}$) with centered moving averages $\{1,3,7,15\}$ (capped at $\max(3,H)$), reading masks $m_{1:H}$ or inferring availability via $|\widetilde{\mathbf{C}}|>10^{-6}$ ($|\Delta\widetilde{\mathbf{C}}|>10^{-5}$ on MMSP). Scale MLPs $f_P, f_R$ use $\mathrm{LayerNorm}\to 48\to d_c$ ($64$ on MMSP; $10{,}432$ params at $d_c{=}32$). The revision head uses width $\min(128,\max(64,d_y))$ with parallel $\mathrm{Conv1d}(5)\to\mathrm{GELU}\to\mathrm{Conv1d}(3)$ ($r{=}3$) and MLP branches, zero-initialized on residual and target-gate projections so Stage~2 starts from $\mathbf{Y}^-$.

\textbf{Autoencoders, joint prior, and update equations.}
Stage-1 causal patch autoencoders $(E_y, D_y)$ and $(E_c, D_c)$ use train-only z-scoring with causal RevIN \citep{kim2022revin} and minimize
\begin{equation}
\mathcal{L}_{\mathrm{AE}} = \tfrac{1}{2}\ell_1\bigl(D(\mathbf{Z}), \mathbf{x}\bigr) + \tfrac{1}{2}\ell_1\bigl(D(\mathbf{Z} + \boldsymbol{\epsilon}_z), \mathbf{x}\bigr) + \lambda_{\mathrm{FFT}}\,\ell_1\bigl(|\mathrm{rFFT}(D(\mathbf{Z}))|, |\mathrm{rFFT}(\mathbf{x})|\bigr),
\label{eq:ae_loss}
\end{equation}
with $\boldsymbol{\epsilon}_z \sim \mathcal{N}(\mathbf{0}, \sigma_z^2 \mathbf{I})$ ($\sigma_z{=}0.050$ numerical, $0.030$ solar) and $\lambda_{\mathrm{FFT}}{=}0.100$ on targets and solar streams ($0$ on numerical covariates). Frozen encoders map histories to $\mathbf{S} = [\mathbf{Z}^y_{1:T}, \mathbf{Z}^c_{1:T}]$, and shared backbone $F$ rolls out coupled latent priors:
\begin{equation}
(\mathbf{Y}^-, \mathbf{C}^-) = F\bigl(\mathbf{S} + \Phi(\mathbf{S})\bigr), \qquad \widehat{\mathbf{y}}^- = D_y(\mathbf{Y}^-).
\label{eq:joint_prior}
\end{equation}
A label-free prefilter computes a 16-dimensional roughness descriptor $\mathbf{r}_{\mathrm{rel}}$ from future-to-past log-ratios of first/second-difference RMS and temporal SD, blends centered moving averages over available steps, and encodes $\mathbf{O} = E_c(\cdot)$. With $\mathbf{e}_h = m_h(\mathbf{o}_h - \mathbf{c}_h^-)$, stop-gradient scale $b_h = \max(10^{-3}, \|\mathrm{sg}(\mathbf{c}_h^-)\|_2)$, and relative discrepancy $\delta_h = \|\mathbf{e}_h\|_2 / b_h$ ($\bar{\delta} = \frac{1}{H}\sum_{h=1}^H \delta_h$), positive scale networks $f_P, f_R$ ($\mathrm{sp}$: softplus) produce Equation~\eqref{eq:cov_update}'s scales and posterior scale $\mathbf{p}_h^+$:
\begin{equation}
\mathbf{p}_h = \mathrm{sp}\bigl(f_P(\mathbf{c}_h^-)\bigr) + 10^{-3}, \qquad
\mathbf{r}_h = \mathrm{sp}\bigl(f_R([\mathbf{e}_h, |\mathbf{e}_h|, |\mathbf{e}_h|/b_h, m_h \cdot \mathbf{r}_{\mathrm{rel}}])\bigr) + 10^{-3}, \qquad
\mathbf{p}_h^+ = (\mathbf{1} - \mathbf{k}_h) \odot \mathbf{p}_h.
\label{eq:pr_nets}
\end{equation}
From $\mathbf{U} = [\mathbf{Y}^-, \mathbf{C}^+, \Delta\mathbf{C}]$ (rows $\mathbf{u}_h$), the parallel residual branches ($B = \mathrm{Conv1D}$, $M = \mathrm{MLP}$ in Equation~\eqref{eq:rf_gate}) apply the vectorized target gate ($r{=}0$ same step; $r{=}3$ within 3 steps) and decode $\widehat{\mathbf{y}}^+ = D_y(\mathbf{Y}^+)$:
\begin{equation}
g_h^{(r)} = m_h^{\mathrm{rf}}\bigl(1 - \exp\bigl[-5 k_h^{\mathrm{rf}}\bigr]\bigr) = \max_{j \in \mathcal{N}_r(h)} g_j, \qquad
\Delta \mathbf{y}_h = g_h^{(r)}\bigl\{B(\mathbf{U})_h + M(\mathbf{u}_h)\bigr\}, \qquad
\mathbf{y}_h^+ = \mathbf{y}_h^- + \Delta \mathbf{y}_h,
\label{eq:target_update}
\end{equation}
where $m_h^{\mathrm{rf}} = \max_{j \in \mathcal{N}_r(h)} m_j$ and $k_h^{\mathrm{rf}} = \max_{j \in \mathcal{N}_r(h)} \max_\ell k_{j,\ell}$ (Corollary~\ref{cor:fallback}b).

\textbf{Stage-2 training and solar satellite fusion.}
On MMSP, an additional historical visual gate refines $\mathbf{Z}^y_{1:T}$ from satellite imagery ($1{:}T$) before Equation~\eqref{eq:joint_prior}, keeping satellite imagery decoupled from future NWP outages. With clean encodings $(\mathbf{Y}^*, \mathbf{C}^*)$ and $A_y(\widetilde{\mathbf{Y}}) = \ell_1(\widetilde{\mathbf{Y}}, \mathbf{Y}^*) + \ell_1(D_y(\widetilde{\mathbf{Y}}), \mathbf{y})$, Stage-2 numerical training minimizes ($\lambda_c{=}0.250$):
\begin{equation}
\mathcal{L}_{\mathrm{num}} = A_y(\mathbf{Y}^+) + 0.350\,A_y(\mathbf{Y}^-) + \lambda_c\underbrace{\bigl\{\ell_1(\mathbf{C}^-, \mathbf{C}^*) + 0.500\,\ell_1(D_c(\mathbf{C}^-), \mathbf{C})\bigr\}}_{\mathcal{L}_{c^-}} + 0.200\,\underbrace{\ell_1(\mathbf{C}^+, \mathbf{C}^*)}_{\mathcal{L}_{\mathrm{post},c}}.
\label{eq:loss_num}
\end{equation}
Tables~\ref{tab:stage2_schedules}--\ref{tab:hyperparams} list training schedules and widths, and Algorithm~\ref{alg:miro} summarizes inference.

\begin{table}[!htb]
\centering
\caption{\textbf{Stage-2 objectives, corruption schedules, and early stopping.} Tuples give $(\text{clean}, \text{jitter}, \text{drift}, \text{outage})$ probabilities (train-mix: $50\%$ clean + $50\%$ training corruption mixture). MixNoise shares identical corruption schedules, validation splits, and fixed test perturbations.}
\label{tab:stage2_schedules}
\vspace{3pt}
\footnotesize
\setlength{\tabcolsep}{3.4pt}
\renewcommand{\arraystretch}{1.06}
\begin{tabularx}{\textwidth}{@{}l l >{\raggedright\arraybackslash}X l@{}}
\toprule
Track & Objective & Training Corruption Schedule & Early Stopping \\
\midrule
Numerical (12, full) & Eq.~\eqref{eq:loss_num} ($0.25\,\mathcal{L}_{c^-}$, $0.20\,\mathcal{L}_{\mathrm{post},c}$) & $(0.45, 0.23, 0.12, 0.20)$; jitter $\sigma{\sim}\mathcal{U}[0.05,0.55]$; AR(1) $\rho{\in}[0.85,0.95]$ ($H{\le}64$) or double MA-21 ($H{>}64$). & 50/50 clean+noisy \\
Numerical (13, partial) & Eq.~\eqref{eq:loss_num} (Free+Aux: masked) & $0.35$ clean / $0.18$ jitter / $0.10$ drift / $0.15$ outage / $0.22$ partial masks (half early end, half random gaps, rate $[0.20, 0.85]$). & 50/50 clean+train-mix \\
MMSP Solar (std.\ / partial) & $\ell_1 + 2.5\,\mathrm{MSE} + 0.25\,\ell_1^{\mathrm{lat}}$; $0.25$ aux. & NWP $(0.65, 0.15, 0.10, 0.10)$ [partial: $0.50/0.12/0.08/0.20\text{ partial}/0.10\text{ out.}$]; satellite $(0.75\text{ clean}, 0.15\text{ jit.}, 0.10\text{ zero})$. & Clean (partial: 50/50) \\
\bottomrule
\end{tabularx}
\end{table}

\begin{table}[!htb]
\centering
\caption{\textbf{Core training hyperparameters.} Adam/AdamW, cosine decay, grad clip $1.0$, dropout $0.0$ ($0.05$ on MMSP/iTransformer); per-dataset PatchTST settings follow official WorldTS (other backbones use $d_{\mathrm{model}}{=}64, d_{\mathrm{ff}}{=}128, e_{\mathrm{layers}}{=}2$).}
\label{tab:hyperparams}
\vspace{3pt}
\footnotesize
\setlength{\tabcolsep}{0pt}
\renewcommand{\arraystretch}{1.08}
\begin{tabular*}{\textwidth}{@{\extracolsep{\fill}}lcccccc@{}}
\toprule
Dataset / Domain & $d_y$ & $d_c$ & Patch $L_p$ & Stage-1 LR & Stage-2 LR & Epochs (S1 / S2) \\
\midrule
NP / DE / PJM / Rapel / Energy & 128 / 160 / 224 / 256 / 32 & 32 & 3 / 3 / 5 / 3 / 3 & $10^{-3}$ & $3{\times}10^{-4}$ & 18 / 20 \\
BE / FR / Colbun & 256 / 128 / 256 & 32 & 3 / 7 / 5 & $5{\times}10^{-4}$ & $3{\times}10^{-4}$ & 18 / 20 \\
Sdwpf m1 / m2 / h1 / h2 & 48 / 64 / 32 / 32 & 32 (h2: 16) & 3 & $5{\times}10^{-4}$ & $3{\times}10^{-4}$ & 18 / 20 \\
MMSP Solar (10 sites) & 128 & 48 & 3 & $1.5{\times}10^{-3}$ & $8{\times}10^{-4}$ & 16 / 24 \\
\bottomrule
\end{tabular*}
\end{table}

\begin{algorithm}[!htb]
\caption{\miro{} Forward Inference (at $m{=}0$, Lines~4--6 yield $\mathbf{e}_h{=}\mathbf{k}_h{=}\mathbf{0}$, $g_h^{(r)}{=}0$, and return $\widehat{\mathbf{y}}^+{\equiv}\widehat{\mathbf{y}}^-$).}
\label{alg:miro}
\small
\begin{algorithmic}[1]
\REQUIRE Histories $(\mathbf{y}_{1:T}, \mathbf{C}_{1:T})$, external forecast covariates $\widetilde{\mathbf{C}} \in \mathbb{R}^{H \times d_x}$, availability mask $m_{1:H} \in \{0,1\}^H$ (or scalar $m$), frozen $(E_y, E_c, D_y)$.
\ENSURE Revised forecast $\widehat{\mathbf{y}}^+$, prior forecast $\widehat{\mathbf{y}}^-$, update gains $\mathbf{K}$, and posterior uncertainty scales $\mathbf{P}^+$.
\STATE \textbf{Joint Prior:} Apply causal standardization and encode $\mathbf{S} = [E_y(\mathbf{y}_{1:T}^{\mathrm{norm}}), E_c(\mathbf{C}_{1:T}^{\mathrm{norm}})]$; roll out $(\mathbf{Y}^-, \mathbf{C}^-) \leftarrow F(\mathbf{S} + \Phi(\mathbf{S}))$ and decode $\widehat{\mathbf{y}}^- \leftarrow D_y(\mathbf{Y}^-)$ (Eq.~\eqref{eq:joint_prior}).
\STATE \textbf{Prefilter:} Partial forecasts use a supplied per-step mask $m_{1:H}$; when omitted, the prefilter infers one scalar availability flag shared across the horizon; compute roughness descriptor $\mathbf{r}_{\mathrm{rel}}$ and smooth available steps of $\widetilde{\mathbf{C}}$; standardize and encode $\mathbf{O} \leftarrow E_c(\cdot)$.
\STATE \textbf{Covariate Update:} For each step $h = 1,\dots,H$:
\STATE \quad Compute $\mathbf{e}_h \leftarrow m_h(\mathbf{o}_h - \mathbf{c}_h^-)$, scales $\mathbf{p}_h, \mathbf{r}_h$ (Eq.~\eqref{eq:pr_nets}), gain $k_{h,\ell} \leftarrow m_h p_{h,\ell} / (p_{h,\ell} + r_{h,\ell} + \varepsilon)$, updated state $\mathbf{c}_h^+ \leftarrow \mathbf{c}_h^- + \mathbf{k}_h \odot \mathbf{e}_h$, and $\mathbf{p}_h^+ \leftarrow (\mathbf{1} - \mathbf{k}_h) \odot \mathbf{p}_h$ (Eq.~\eqref{eq:cov_update}).
\STATE \textbf{Target Revision:} With $\mathbf{U} = [\mathbf{Y}^-, \mathbf{C}^+, \Delta\mathbf{C}]$ (rows $\mathbf{u}_h$) and target-gate radius $r \in \{0, 3\}$ (same step vs.\ within 3 steps), compute $g_h^{(r)} \leftarrow \max_{j \in \mathcal{N}_r(h)} g_j$ and $\mathbf{y}_h^+ \leftarrow \mathbf{y}_h^- + g_h^{(r)}\{B(\mathbf{U})_h + M(\mathbf{u}_h)\}$ (Eqs.~\eqref{eq:rf_gate}, \eqref{eq:target_update}).
\STATE Decode $\widehat{\mathbf{y}}^+ \leftarrow D_y(\mathbf{Y}^+)$ and \textbf{return} $\widehat{\mathbf{y}}^+, \widehat{\mathbf{y}}^-, \mathbf{K}, \mathbf{P}^+$.
\end{algorithmic}
\end{algorithm}

\FloatBarrier
\section{Analysis of Forecast Revision}
\label{app:math}

{\setlength{\jot}{5.5pt}%
\setlength{\abovedisplayskip}{6pt plus 2pt minus 1pt}%
\setlength{\belowdisplayskip}{6pt plus 2pt minus 1pt}%
\setlength{\abovedisplayshortskip}{4pt plus 2pt}%
\setlength{\belowdisplayshortskip}{4pt plus 2pt}%
\linespread{1.04}\selectfont

We first establish the properties governing missing-forecast behavior---exact outage and deep-gap fallback, missing-step covariate fidelity, and neighbor coverage (Appendix~\ref{app:math_fallback})---and then summarize the scalar motivation, sigmoid identity, and perturbation sensitivity decomposition of the update gain (Appendix~\ref{app:math_contract}). Complete self-contained proofs follow below; code and machine-checked Lean~4 formalizations will be linked in a subsequent release.

\subsection{Outage Fallback, Missing-Step Fidelity, and Neighbor Coverage}
\label{app:math_fallback}

{\tcbset{unbreakable, left=9pt, right=9pt, top=6pt, bottom=6pt, before skip=7pt, after skip=6pt}%
\begin{corollarybox}{Exact Outage Fallback and Neighborhood Target Gating}{cor:fallback}
\begin{enumerate}\setlength{\itemsep}{4pt}\setlength{\topsep}{1pt}\setlength{\parsep}{0pt}\setlength{\leftmargin}{1.6em}
\item[\textbf{(a)}] \textbf{Exact full-outage reversion.} When external forecasts are absent ($m_h \equiv 0$), Equations~\eqref{eq:cov_update}, \eqref{eq:pr_nets}, and~\eqref{eq:target_update} enforce $\mathbf{e}_h = \mathbf{0}$, $\mathbf{k}_h = \mathbf{0}$, and $g_h^{(r)} = 0$ for all $h$ and $r \ge 0$, so $\mathbf{c}_h^+ \equiv \mathbf{c}_h^-$, $\mathbf{p}_h^+ \equiv \mathbf{p}_h$, $\mathbf{Y}^+ \equiv \mathbf{Y}^-$, and $\widehat{\mathbf{y}}^+ = D_y(\mathbf{Y}^+) \equiv D_y(\mathbf{Y}^-) = \widehat{\mathbf{y}}^-$.

\item[\textbf{(b)}] \textbf{Partial forecasts and neighborhood target gating ($r \ge 0$).} Under any binary mask $m_{1:H} \in \{0,1\}^H$ with $\mathcal{N}_r(h) = \{j : |j - h| \le r\}$, $m_h^{\mathrm{rf}} = \max_{j \in \mathcal{N}_r(h)} m_j$, and $k_h^{\mathrm{rf}} = \max_{j \in \mathcal{N}_r(h)} \max_\ell k_{j,\ell}$:
(i)~missing steps keep covariates anchored locally ($m_h{=}0 \implies \mathbf{c}_h^+ \equiv \mathbf{c}_h^-$);
(ii)~the vectorized gate $m_h^{\mathrm{rf}}(1 - \exp(-5 k_h^{\mathrm{rf}}))$ equals $\max_{j \in \mathcal{N}_r(h)} g_j$ identically;
(iii)~$\operatorname{supp}(\Delta\mathbf{Y}) \subseteq \mathcal{N}_r(\operatorname{supp}(m))$, so deep gaps ($m_j{=}0$ on $\mathcal{N}_r(h)$) preserve $\mathbf{y}_h^+ \equiv \mathbf{y}_h^-$ (and decoded $\hat{y}_h^+ \equiv \hat{y}_h^-$ at distance $\ge L_p$ past the last active step by causality of $D_y$); and
(iv)~any observed neighbor in $\mathcal{N}_r(h)$ yields $g_h^{(r)} > 0$, with $r{=}0$ recovering same-step fallback on $\mathcal{N}_0(h) = \{h\}$.
\end{enumerate}
\end{corollarybox}}

\begin{proof}[\normalfont\bfseries Proof of Corollary~\ref{cor:fallback}.]
\textbf{(a)} Substituting $m_h \equiv 0$ into Equations~\eqref{eq:cov_update}, \eqref{eq:pr_nets}, and~\eqref{eq:target_update} gives $\mathbf{e}_h = \mathbf{0}$, $\mathbf{k}_h = \mathbf{0}$, $m_h^{\mathrm{rf}} = 0$, and $g_h^{(r)} = 0$ for every $h$ and $r \ge 0$, whence $\mathbf{c}_h^+ \equiv \mathbf{c}_h^-$, $\mathbf{p}_h^+ \equiv \mathbf{p}_h$, $\mathbf{Y}^+ \equiv \mathbf{Y}^-$, and $\widehat{\mathbf{y}}^+ \equiv \widehat{\mathbf{y}}^-$.\par\smallskip
\noindent\textbf{(b)} Part~(i) follows directly from $m_h{=}0 \implies \mathbf{k}_h{=}\mathbf{0}$ in Equation~\eqref{eq:cov_update}. For~(ii)--(iv), consider $\mathcal{N}_r(h)$: if $m_j{=}0$ for all $j \in \mathcal{N}_r(h)$, then $m_h^{\mathrm{rf}} = 0$ and $k_{j,\ell} = 0$ on $\mathcal{N}_r(h)$, so both gate forms equal $0$ and $\mathbf{y}_h^+ = \mathbf{y}_h^-$ (with causality of $D_y$ giving decoded equality at distance $\ge L_p$). If instead some $j \in \mathcal{N}_r(h)$ has $m_j{=}1$, then $m_h^{\mathrm{rf}} = 1$ and $k_{j,\ell} > 0$; since $x \mapsto 1 - \exp(-5x)$ is strictly increasing on $[0,\infty)$ and vanishes at $0$,
\[
\max_{j \in \mathcal{N}_r(h)} g_j
= \max_{j \in \mathcal{N}_r(h)} \bigl(1 - \exp(-5\max_\ell k_{j,\ell})\bigr)
= 1 - \exp\Bigl(-5 \max_{j \in \mathcal{N}_r(h)} \max_\ell k_{j,\ell}\Bigr)
= m_h^{\mathrm{rf}}\bigl(1 - \exp(-5 k_h^{\mathrm{rf}})\bigr) > 0,
\]
establishing~(ii) and~(iv), with $r{=}0$ reducing $\mathcal{N}_0(h)$ to $\{h\}$.
\end{proof}

\smallskip
\begin{propbox}{Missing-Step Covariate Fidelity: Prior vs.\ Zero Anchoring}{prop:missing_lead_gap}
At any missing step ($m_h{=}0$) with true covariate latent $\mathbf{c}_h^*$ and predicted covariate $\mathbf{c}_h^-$, compare prior-anchored updating $\mathbf{c}_h^+ = \mathbf{c}_h^- + \mathbf{k}_h \odot \mathbf{e}_h$ against zero-anchored gated encoding $\tilde{\mathbf{c}}_h^{\mathrm{zero}} = \boldsymbol{\Gamma}_h \odot (m_h \mathbf{o}_h)$ (as in Free+Aux, Appendix~\ref{app:attribution}, with learned sigmoid gate $\boldsymbol{\Gamma}_h \in (0,1)^{d_c}$). Their expected squared-error difference is
\begin{equation}
\mathbb{E}\bigl[\|\tilde{\mathbf{c}}_h^{\mathrm{zero}} - \mathbf{c}_h^*\|_2^2\bigr]
- \mathbb{E}\bigl[\|\mathbf{c}_h^+ - \mathbf{c}_h^*\|_2^2\bigr]
= \mathbb{E}\bigl[\|\mathbf{c}_h^*\|_2^2\bigr]
- \mathbb{E}\bigl[\|\mathbf{c}_h^- - \mathbf{c}_h^*\|_2^2\bigr],
\label{eq:missing_lead_gap}
\end{equation}
which is strictly positive whenever the predicted covariate outperforms a zero predictor.
\end{propbox}

\begin{proof}[\normalfont\bfseries Proof of Proposition~\ref{prop:missing_lead_gap}.]
At $m_h{=}0$, $\tilde{\mathbf{c}}_h^{\mathrm{zero}} \equiv \mathbf{0}$ and $\mathbf{c}_h^+ \equiv \mathbf{c}_h^-$ pointwise; substituting into the left-hand side yields Equation~\eqref{eq:missing_lead_gap}.
\end{proof}

\smallskip
\begin{propbox}{Neighborhood Coverage Contrast: Random Gaps vs.\ Early End}{prop:rf_coverage}
Let $r \ge 0$ be the target-gate radius in Equation~\eqref{eq:rf_gate}.
\begin{enumerate}\setlength{\itemsep}{3.5pt}\setlength{\topsep}{2pt}\setlength{\parsep}{0pt}
\item[\textbf{(i)}] \textbf{Interior random gaps.} For any interior missing step $h$ ($r < h \le H{-}r$, ignoring boundary effects) with $m_h{=}0$, the punctured neighborhood $\mathcal{N}_r(h)\setminus\{h\}$ contains $2r$ distinct steps. Under i.i.d.\ missingness probability $p \in (0,1)$, the probability that at least one neighbor is observed (activating $g_h^{(r)} > 0$) is
\begin{equation}
\mathbb{P}\bigl(\exists j \in \mathcal{N}_r(h) : m_j = 1 \mid m_h = 0\bigr) = 1 - p^{2r},
\label{eq:rand_drop_cov}
\end{equation}
which vanishes at $r{=}0$, increases strictly with $r$, and evaluates at $r{=}3$ to $99.994\%$ ($p{=}0.2$), $98.438\%$ ($p{=}0.5$), and $73.786\%$ ($p{=}0.8$).
\item[\textbf{(ii)}] \textbf{Early end (trailing missing block).} For a trailing missing block of length $1 \le L < H$ ($m_{H-L}{=}1$ and $m_h{=}0$ for $h > H{-}L$), only the first $\min(r, L)$ missing steps lie within radius $r$ of the last observed step, yielding covered fraction $\min(r, L)/L \le r/L$ ($3/180 \approx 1.67\%$ at $r{=}3, H{=}360, L{=}180$).
\end{enumerate}
\end{propbox}

\begin{proof}[\normalfont\bfseries Proof of Proposition~\ref{prop:rf_coverage}.]
\textbf{(i)} For $r < h \le H{-}r$, the shift $k \mapsto h - r + k$ bijects $\{0,\dots,2r\}$ onto $\mathcal{N}_r(h)$, so $|\mathcal{N}_r(h)\setminus\{h\}| = 2r$. By independence,
\[
\mathbb{P}\bigl(\exists j \in \mathcal{N}_r(h) : m_j = 1 \mid m_h = 0\bigr)
= 1 - \prod_{j \in \mathcal{N}_r(h)\setminus\{h\}} \mathbb{P}(m_j = 0)
= 1 - p^{2r},
\]
which is strictly increasing in $r$ since $p^{2r_2} < p^{2r_1}$ for $r_1 < r_2$ and $p \in (0,1)$.
\textbf{(ii)} The last observed index $H{-}L$ lies in $\mathcal{N}_r(h)$ iff $H{-}L < h \le \min(H, H{-}L{+}r)$, covering $\min(r, L)$ of the $L$ steps.
\end{proof}

\subsection{Update-Gain Interpretation and Perturbation Sensitivity}
\label{app:math_contract}

\textbf{Correlated-error scalar optimum.}
Let $\epsilon_- = c^- - x^*$ (variance $p$) and $\epsilon_o = o - x^*$ (variance $r$) be zero-mean scalar errors with cross-covariance $\gamma = \mathbb{E}[\epsilon_-\epsilon_o]$ and $v = p + r - 2\gamma > 0$. Completing the square in $k$ gives
\[
\mathbb{E}\bigl[\bigl((1 - k)\epsilon_- + k\epsilon_o\bigr)^2\bigr]
= (1 - k)^2 p + k^2 r + 2k(1 - k)\gamma
= v(k - k^*)^2 + \frac{pr - \gamma^2}{v}, \qquad
k^* = \frac{p - \gamma}{p + r - 2\gamma},
\]
which is the unique minimizer and satisfies $0 \le k^* \le 1$ iff $\gamma \le \min(p, r)$. Setting $\gamma{=}0$ yields $p/(p+r)$; \miro{} adopts this positive-scale ratio as a bounded data-dependent gain without assuming uncorrelated errors.

\textbf{Sigmoid identity and monotone posterior scale.}
For any $p_{h,\ell}, r_{h,\ell}, \varepsilon > 0$ at $m_h{=}1$, dividing numerator and denominator by $p_{h,\ell}$ and substituting $k_{h,\ell}$ into $p_{h,\ell}^+ = (1 - k_{h,\ell})p_{h,\ell} = p_{h,\ell}(r_{h,\ell}+\varepsilon)/(p_{h,\ell}+r_{h,\ell}+\varepsilon)$ yields
\[
k_{h,\ell} = \frac{p_{h,\ell}}{p_{h,\ell} + r_{h,\ell} + \varepsilon}
= \mathrm{sigm}\bigl(\log p_{h,\ell} - \log(r_{h,\ell} + \varepsilon)\bigr), \qquad
\frac{\partial p_{h,\ell}^+}{\partial r_{h,\ell}} = \frac{p_{h,\ell}^2}{(p_{h,\ell} + r_{h,\ell} + \varepsilon)^2} > 0,
\]
with $\lim_{r_{h,\ell}\to\infty} p_{h,\ell}^+ = p_{h,\ell}$. The logistic identity explains why \miro{} and a matched-input sigmoid gain perform closely in Appendix~\ref{app:portability}, while monotonicity explains why $\bar{p}_h^+$ rises toward $\bar{p}_h$ under stronger forecast noise (Figure~\ref{fig:app_microscope}).

\textbf{Perturbation sensitivity decomposition.}
For two encoded external forecasts $\mathbf{O}_1, \mathbf{O}_2$ at $m{=}1$ sharing the same history prior $(\mathbf{Y}^-, \mathbf{C}^-)$, let $\Delta\mathbf{C}_i = \mathbf{K}(\mathbf{O}_i)\odot(\mathbf{O}_i - \mathbf{C}^-)$ and $\mathbf{C}_i^+ = \mathbf{C}^- + \Delta\mathbf{C}_i$. Adding and subtracting $\mathbf{K}(\mathbf{O}_1)\odot(\mathbf{O}_2 - \mathbf{C}^-)$ yields the exact two-channel decomposition
\begin{equation}
\mathbf{C}_1^+ - \mathbf{C}_2^+ = \Delta\mathbf{C}_1 - \Delta\mathbf{C}_2
= \mathbf{K}(\mathbf{O}_1)\odot(\mathbf{O}_1 - \mathbf{O}_2) + \bigl(\mathbf{K}(\mathbf{O}_1) - \mathbf{K}(\mathbf{O}_2)\bigr)\odot(\mathbf{O}_2 - \mathbf{C}^-).
\label{eq:sens_decomp}
\end{equation}
A forecast perturbation therefore affects the updated covariate state both directly (weighted by the gain $\mathbf{K}(\mathbf{O}_1)$) and indirectly by shifting the gain itself (weighted by the prior discrepancy $\mathbf{O}_2 - \mathbf{C}^-$). The coupling term vanishes identically for a fixed deterministic gain or whenever $\mathbf{O}_2 = \mathbf{C}^-$. Figure~\ref{fig:app_ood} illustrates how the learned gain responds to increasing forecast perturbations.
}

\FloatBarrier
\section{Full Numerical Results and Out-of-Distribution Stress}
\label{app:bench}

\begin{figure}[!htbp]
\centering
\includegraphics[width=\textwidth]{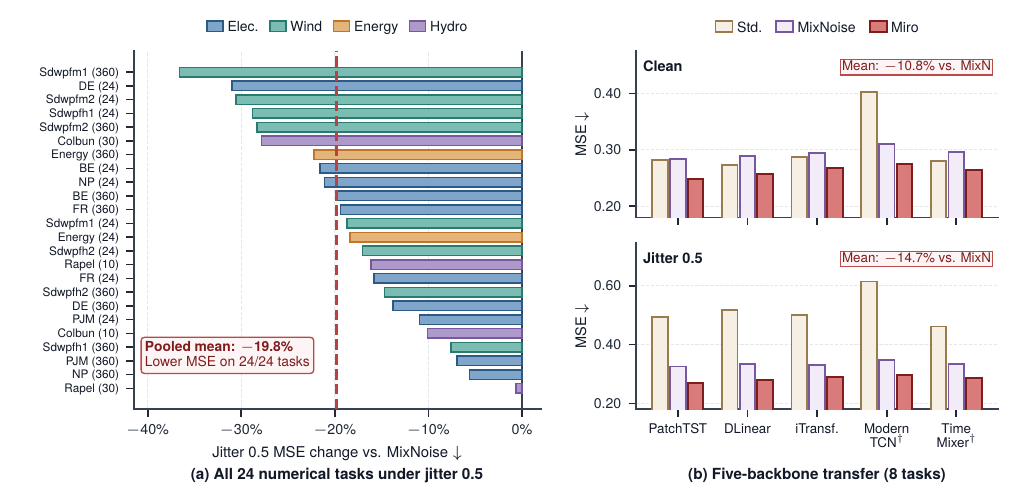}
\caption{\textbf{Per-task jitter reductions and five-backbone transfer.} \textbf{(a)}~Percentage MSE change of \miro{} vs.\ MixNoise under jitter ($\sigma{=}0.5$) across all 24 numerical tasks (Table~\ref{tab:full24_stress}); \miro{} lowers error on all 24 tasks ($-19.8\%$ pooled mean). \textbf{(b)}~Clean and jitter-0.5 MSE across five dynamics backbones on eight tasks (Table~\ref{tab:backbones}; $^\dagger$latent adaptation), showing consistent gains over both standard and noise-trained baselines.}
\label{fig:app_24task_backbones}
\end{figure}

Tables~\ref{tab:full24_clean_j03}--\ref{tab:full24_stress} expand Tables~\ref{tab:num_clean}--\ref{tab:num_stress} into per-task MSE across all 24 numerical tasks and all five forecast conditions (including Jitter $\sigma{=}0.3$), placing \miro{}, WorldTS, MixNoise, and NoPrior side-by-side (visualized alongside five-backbone transfer in Figure~\ref{fig:app_24task_backbones}). Table~\ref{tab:wilcoxon_3seed} reports exact two-sided paired Wilcoxon tests across all 24 tasks (Panel~A) alongside three-seed stability across the 12 multi-seed tasks (Panel~B); aggregating to the 12 dataset means against MixNoise yields $p{=}4.9{\times}10^{-4}$ under jitter ($7.8{\times}10^{-3}$ across the 8 non-wind datasets), $p{=}0.027$ under drift, and $p{=}0.339$ under mean-filled outage.

\begin{figure}[!htb]
\centering
\includegraphics[width=\textwidth]{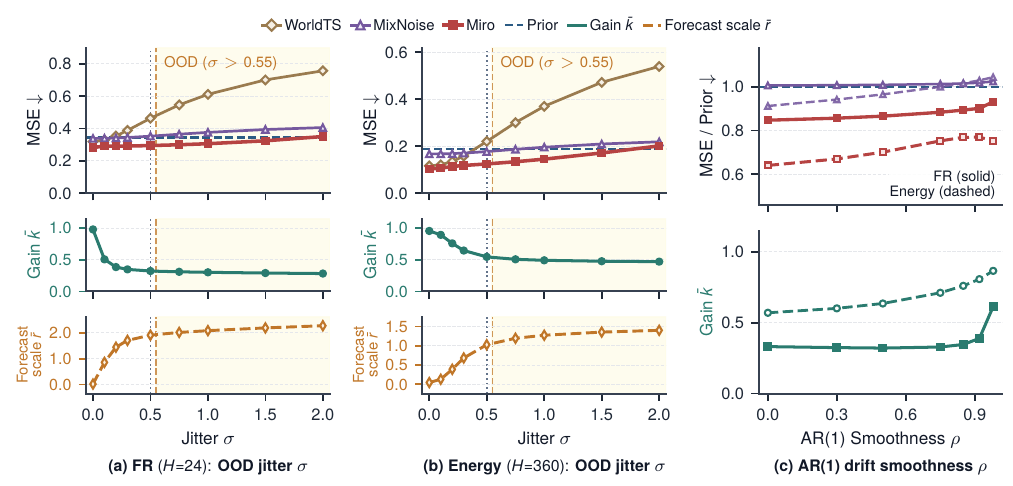}
\caption{\textbf{Continuous OOD jitter ($\sigma \to 2.0$) and AR(1) drift smoothness ($\rho \in [0, 0.98]$, single seed).} Target MSE, mean gain $\bar{k}$, and mean forecast scale $\bar{r}$ on FR ($H{=}24$) and Energy ($H{=}360$).}
\label{fig:app_ood}
\end{figure}

Figure~\ref{fig:app_ood} evaluates continuous out-of-distribution jitter up to $\sigma{=}2.0$ ($3.64\times$ the training ceiling) and AR(1) drift smoothness ($\rho \in [0, 0.98]$). Across the tested jitter levels, the mean forecast scale $\bar{r}$ increases while the mean update gain $\bar{k}$ decreases, and single-seed $\sigma{=}2.0$ MSE remains ahead of MixNoise and WorldTS on FR $H{=}24$ ($0.350$ vs.\ $0.405/0.756$; prior $0.344$), NP $H{=}24$ ($0.232$ vs.\ $0.282/3.325$; prior $0.257$), and Energy $H{=}360$ ($0.201$ vs.\ $0.219/0.540$; prior $0.189$). Under an $80\%$ full-horizon outage, \miro{} lowers Energy MSE from $0.354$ (MixNoise) to $0.215$, while MixNoise achieves lower error on short-horizon FR ($0.377$ vs.\ $0.489$) and NP ($0.264$ vs.\ $0.269$). Under mask-trained $80\%$ random gaps, step-wise masking lowers Energy MSE from $0.235$ (scalar mask) to $0.184$, compared with $0.328$ vs.\ $0.322$ on FR and $0.218$ vs.\ $0.200$ on NP.

\begin{table}[!htbp]
\centering
\caption{\textbf{Full 24-task numerical MSE under Clean and Jitter ($\sigma{=}0.3$) external forecasts.} Single-seed NoPrior is a lighter prefiltered direct control without $\mathbf{C}^-$, cross-channel mixing, dual-path revision, or covariate supervision (WTS: WorldTS; MixN: MixNoise; best in \best{red bold}, second in \second{blue underlined} per condition).}
\label{tab:full24_clean_j03}
\vspace{3pt}
\footnotesize
\setlength{\tabcolsep}{1.75pt}
\renewcommand{\arraystretch}{1.08}
\resizebox{\textwidth}{!}{%
\begin{tabular}{lc *{8}{c} p{5pt} lc *{8}{c}}
\toprule
\rule[-2.6pt]{0pt}{11.0pt} & & \multicolumn{4}{c}{Clean} & \multicolumn{4}{c}{Jitter ($\sigma{=}0.3$)} & & & & \multicolumn{4}{c}{Clean} & \multicolumn{4}{c}{Jitter ($\sigma{=}0.3$)} \\
\cmidrule(lr){3-6}\cmidrule(lr){7-10}\cmidrule(lr){14-17}\cmidrule(lr){18-21}
\rule[-2.6pt]{0pt}{11.5pt}Dataset & $H$ & \textbf{\miro{}} & WTS & MixN & NoPrior & \textbf{\miro{}} & WTS & MixN & NoPrior & & Dataset & $H$ & \textbf{\miro{}} & WTS & MixN & NoPrior & \textbf{\miro{}} & WTS & MixN & NoPrior \\
\midrule
BE & 24 & \best{0.332} & 0.371 & 0.395 & \second{0.340} & \best{0.331} & 0.484 & 0.411 & \second{0.350} & & PJM & 24 & \second{0.057} & \best{0.056} & 0.059 & \second{0.057} & \best{0.057} & 0.102 & 0.063 & \second{0.058} \\
BE & 360 & \best{0.421} & 0.461 & 0.523 & \second{0.438} & \best{0.437} & 0.579 & 0.537 & \second{0.450} & & PJM & 360 & \second{0.120} & \best{0.113} & 0.127 & \second{0.120} & \second{0.125} & 0.178 & 0.131 & \best{0.124} \\
Colbun & 10 & \best{0.049} & 0.058 & \second{0.056} & 0.059 & \best{0.050} & 0.059 & \second{0.056} & 0.059 & & Rapel & 10 & \second{0.180} & \best{0.167} & 0.221 & 0.185 & \second{0.183} & \best{0.172} & 0.221 & 0.188 \\
Colbun & 30 & \best{0.088} & 0.124 & \second{0.122} & 0.159 & \best{0.088} & 0.124 & \second{0.122} & 0.159 & & Rapel & 30 & \best{0.341} & \second{0.346} & \second{0.346} & 0.379 & \best{0.343} & 0.348 & \second{0.347} & 0.380 \\
DE & 24 & \best{0.219} & 0.267 & 0.315 & \second{0.239} & \best{0.250} & 0.433 & 0.352 & \second{0.266} & & Sdwpfh1 & 24 & 0.373 & \best{0.367} & 0.391 & \second{0.370} & \best{0.409} & 0.677 & 0.568 & \second{0.423} \\
DE & 360 & \second{0.397} & 0.401 & 0.436 & \best{0.390} & \second{0.426} & 0.655 & 0.477 & \best{0.417} & & Sdwpfh1 & 360 & 0.346 & \best{0.331} & \second{0.332} & 0.424 & \best{0.363} & \second{0.396} & \best{0.363} & 0.433 \\
Energy & 24 & \best{0.047} & \second{0.050} & 0.073 & 0.064 & \best{0.062} & 0.107 & 0.077 & \second{0.066} & & Sdwpfh2 & 24 & 0.468 & \best{0.377} & \second{0.380} & 0.412 & \second{0.517} & 0.680 & 0.568 & \best{0.489} \\
Energy & 360 & \best{0.103} & \second{0.115} & 0.150 & 0.131 & \best{0.117} & 0.161 & 0.153 & \second{0.134} & & Sdwpfh2 & 360 & \best{0.397} & 0.410 & \second{0.401} & 0.416 & \best{0.408} & 0.467 & 0.442 & \second{0.429} \\
FR & 24 & \best{0.287} & 0.331 & 0.334 & \second{0.309} & \best{0.291} & 0.404 & 0.342 & \second{0.319} & & Sdwpfm1 & 24 & \best{0.346} & \second{0.389} & 0.403 & 0.397 & \best{0.395} & 0.690 & 0.489 & \second{0.416} \\
FR & 360 & \best{0.411} & 0.441 & 0.544 & \second{0.422} & \best{0.422} & 0.508 & 0.538 & \second{0.433} & & Sdwpfm1 & 360 & \best{0.311} & 0.382 & 0.380 & \second{0.328} & \best{0.328} & 0.517 & 0.484 & \second{0.348} \\
NP & 24 & \best{0.156} & 0.172 & 0.201 & \second{0.171} & \best{0.165} & 0.307 & 0.207 & \second{0.182} & & Sdwpfm2 & 24 & \best{0.378} & 0.435 & 0.453 & \second{0.411} & \best{0.407} & 0.753 & 0.596 & \second{0.424} \\
NP & 360 & 0.416 & \second{0.412} & 0.444 & \best{0.410} & \best{0.429} & 0.605 & 0.454 & \second{0.432} & & Sdwpfm2 & 360 & \best{0.334} & 0.401 & 0.361 & \second{0.347} & \best{0.354} & 0.653 & 0.457 & \second{0.377} \\
\midrule
\multicolumn{11}{r}{\textbf{24-Task Mean:}\rule[-3.0pt]{0pt}{0pt}} & -- & -- & \best{0.274} & \second{0.291} & 0.310 & \second{0.291} & \best{0.290} & 0.419 & 0.352 & \second{0.306} \\
\bottomrule
\end{tabular}}
\end{table}

\begin{table}[!htbp]
\centering
\caption{\textbf{Full 24-task numerical MSE under Jitter ($\sigma{=}0.5$), AR(1) Drift, and Outage (mean).} Same models and highlighting as Table~\ref{tab:full24_clean_j03} (best in \best{red bold}, second in \second{blue underlined} per condition).}
\label{tab:full24_stress}
\vspace{3pt}
\footnotesize
\setlength{\tabcolsep}{3.6pt}
\renewcommand{\arraystretch}{1.06}
\resizebox{\textwidth}{!}{%
\begin{tabular}{lc *{12}{c}}
\toprule
\rule[-2.6pt]{0pt}{11.0pt} & & \multicolumn{4}{c}{Jitter ($\sigma{=}0.5$)} & \multicolumn{4}{c}{AR(1) Drift} & \multicolumn{4}{c}{Outage (mean)} \\
\cmidrule(lr){3-6}\cmidrule(lr){7-10}\cmidrule(lr){11-14}
\rule[-2.6pt]{0pt}{11.5pt}Dataset & $H$ & \textbf{\miro{}} & WorldTS & MixNoise & NoPrior & \textbf{\miro{}} & WorldTS & MixNoise & NoPrior & \textbf{\miro{}} & WorldTS & MixNoise & NoPrior \\
\midrule
BE & 24 & \best{0.333} & 0.562 & 0.425 & \second{0.357} & \best{0.351} & 0.488 & 0.415 & \second{0.365} & \best{0.368} & 0.791 & 0.450 & \second{0.389} \\
BE & 360 & \best{0.443} & 0.692 & 0.553 & \second{0.461} & \best{0.484} & 0.588 & 0.564 & \second{0.508} & \best{0.552} & 0.871 & 0.591 & \second{0.554} \\
Colbun & 10 & \best{0.050} & 0.059 & \second{0.056} & 0.059 & \best{0.050} & 0.060 & \second{0.056} & 0.059 & \second{0.067} & 0.070 & \best{0.066} & \second{0.067} \\
Colbun & 30 & \best{0.088} & 0.126 & \second{0.122} & 0.159 & \best{0.089} & 0.126 & \second{0.123} & 0.159 & 0.210 & \second{0.188} & \best{0.187} & 0.256 \\
DE & 24 & \best{0.268} & 0.608 & 0.389 & \second{0.285} & \best{0.356} & 0.508 & \second{0.408} & \best{0.356} & \best{0.437} & 1.277 & 0.582 & \second{0.439} \\
DE & 360 & \second{0.450} & 0.890 & 0.522 & \best{0.445} & 0.579 & 0.624 & \second{0.561} & \best{0.560} & \second{0.809} & 1.361 & 0.853 & \best{0.802} \\
Energy & 24 & \best{0.066} & 0.182 & 0.081 & \second{0.069} & \best{0.078} & 0.135 & 0.083 & \second{0.079} & \best{0.105} & 0.528 & 0.112 & \second{0.107} \\
Energy & 360 & \best{0.125} & 0.228 & 0.160 & \second{0.139} & \best{0.149} & 0.237 & 0.180 & \second{0.165} & \best{0.192} & 0.688 & 0.353 & \second{0.198} \\
FR & 24 & \best{0.295} & 0.481 & 0.350 & \second{0.328} & \best{0.313} & 0.457 & 0.352 & \second{0.343} & \best{0.344} & 0.821 & 0.387 & \second{0.381} \\
FR & 360 & \best{0.429} & 0.599 & 0.532 & \second{0.444} & \best{0.472} & 0.582 & 0.565 & \second{0.480} & \second{0.518} & 0.860 & \best{0.517} & \best{0.517} \\
NP & 24 & \best{0.169} & 0.550 & 0.214 & \second{0.189} & \best{0.182} & 0.520 & \second{0.220} & 0.226 & \best{0.256} & 1.594 & 0.265 & \second{0.262} \\
NP & 360 & \best{0.445} & 0.935 & 0.471 & \second{0.459} & \second{0.589} & 0.777 & \best{0.522} & 0.629 & \best{0.585} & 1.475 & 0.712 & \second{0.590} \\
PJM & 24 & \best{0.060} & 0.169 & 0.068 & \second{0.061} & \second{0.073} & 0.107 & \best{0.072} & 0.077 & \best{0.078} & 0.302 & 0.094 & \second{0.079} \\
PJM & 360 & \best{0.129} & 0.261 & \second{0.138} & \best{0.129} & \second{0.140} & 0.156 & \best{0.137} & 0.150 & \best{0.192} & 0.314 & 0.204 & \second{0.197} \\
Rapel & 10 & \second{0.185} & \best{0.176} & 0.221 & 0.189 & \second{0.184} & \best{0.182} & 0.221 & 0.190 & \best{0.209} & 0.326 & 0.233 & \second{0.212} \\
Rapel & 30 & \best{0.346} & 0.351 & \second{0.348} & 0.381 & \second{0.352} & 0.354 & \best{0.349} & 0.387 & 0.443 & \second{0.442} & \best{0.380} & 0.473 \\
Sdwpfh1 & 24 & \best{0.423} & 0.715 & 0.594 & \second{0.450} & \best{0.490} & 0.681 & 0.577 & \second{0.501} & 0.771 & 0.816 & \second{0.713} & \best{0.685} \\
Sdwpfh1 & 360 & \best{0.377} & 0.466 & \second{0.408} & 0.440 & 0.450 & \second{0.427} & \best{0.409} & 0.469 & \second{0.883} & 0.956 & \best{0.837} & 0.977 \\
Sdwpfh2 & 24 & \best{0.509} & 0.719 & 0.614 & \second{0.525} & 0.596 & 0.695 & \best{0.563} & \second{0.589} & \best{0.796} & 0.909 & \second{0.817} & 0.830 \\
Sdwpfh2 & 360 & \best{0.422} & 0.531 & 0.494 & \second{0.439} & 0.503 & 0.490 & \best{0.473} & \second{0.476} & \best{1.004} & 1.118 & \second{1.014} & 1.089 \\
Sdwpfm1 & 24 & \best{0.406} & 0.710 & 0.500 & \second{0.433} & \best{0.447} & 0.699 & 0.488 & \second{0.463} & \second{0.574} & 0.745 & \best{0.542} & 0.582 \\
Sdwpfm1 & 360 & \best{0.340} & 0.583 & 0.537 & \second{0.370} & \best{0.432} & 0.547 & 0.522 & \second{0.443} & 0.937 & \second{0.915} & \best{0.869} & 0.950 \\
Sdwpfm2 & 24 & \best{0.424} & 0.774 & 0.610 & \second{0.450} & \best{0.477} & 0.753 & 0.603 & \second{0.496} & \second{0.769} & 0.831 & \best{0.673} & 0.798 \\
Sdwpfm2 & 360 & \best{0.369} & 0.775 & 0.514 & \second{0.405} & \best{0.469} & 0.729 & 0.523 & \second{0.482} & \second{1.032} & 1.050 & 1.070 & \best{1.013} \\
\midrule
\textbf{24-Task Mean}\rule[-3.0pt]{0pt}{0pt} & -- & \best{0.298} & 0.506 & 0.372 & \second{0.319} & \best{0.346} & 0.455 & 0.374 & \second{0.361} & \best{0.505} & 0.802 & 0.522 & \second{0.519} \\
\bottomrule
\end{tabular}}
\end{table}

\begin{table}[!htbp]
\centering
\caption{\textbf{Paired statistical tests (24 tasks) and multi-seed stability (12 tasks).} \textbf{Panel A}: exact two-sided Wilcoxon across 24 tasks (\best{red bold}: 24/24 vs.\ MixNoise); per-dataset aggregation ($n{=}12$) gives $p{=}0.092$ Clean vs.\ WorldTS ($8/12$), $p{=}4.9{\times}10^{-4}$ Jitter~0.5 ($12/12$), $p{=}0.027$ Drift ($9/12$), and $p{=}0.339$ Outage ($7/12$) vs.\ MixNoise. \textbf{Panel B}: 3-seed MSE $\pm$ SD across 12 tasks (one horizon per dataset; max \miro{} SD $0.0082$; best in \best{red bold}, second-best in \second{blue underlined}).}
\label{tab:wilcoxon_3seed}
\vspace{3pt}
\fontsize{7.4}{8.5}\selectfont
\setlength{\tabcolsep}{4.0pt}
\renewcommand{\arraystretch}{1.08}
\begin{tabularx}{\textwidth}{@{}>{\raggedright\arraybackslash}X l c r r@{}}
\toprule
\rule[-2.4pt]{0pt}{10.0pt}\textbf{Panel A (24 tasks):} Condition & Baseline & Lower (/24) & vs.\ Baseline & Exact $p$-value \\
\midrule
Clean         & WorldTS / MixNoise / NoPrior & 17 / 22 / 19 & $-5.8\%$ / $-11.7\%$ / $-5.7\%$ & $1.2{\times}10^{-2}$ / $1.5{\times}10^{-4}$ / $6.5{\times}10^{-4}$ \\
Jitter 0.3    & WorldTS / MixNoise / NoPrior & 23 / \best{24} / 21 & $-30.8\%$ / \best{$-$17.7\%} / $-5.4\%$ & $6.0{\times}10^{-7}$ / $1.2{\times}10^{-7}$ / $2.4{\times}10^{-4}$ \\
Jitter 0.5    & WorldTS / MixNoise / NoPrior & 23 / \best{24} / 23 & $-41.1\%$ / \best{$-$19.8\%} / $-6.7\%$ & $6.0{\times}10^{-7}$ / $1.2{\times}10^{-7}$ / $1.2{\times}10^{-6}$ \\
AR(1) Drift   & WorldTS / MixNoise / NoPrior & 21 / 16 / 21 & $-23.9\%$ / $-7.6\%$ / $-4.0\%$ & $6.6{\times}10^{-6}$ / $1.1{\times}10^{-2}$ / $1.1{\times}10^{-3}$ \\
Outage (mean) & WorldTS / MixNoise / NoPrior & 21 / 15 / 20 & $-37.0\%$ / $-3.1\%$ / $-2.5\%$ & $5.1{\times}10^{-6}$ / $3.2{\times}10^{-1}$ / $3.9{\times}10^{-3}$ \\
\bottomrule
\end{tabularx}\par\vspace{6pt}
\footnotesize
\setlength{\tabcolsep}{6.0pt}
\renewcommand{\arraystretch}{1.08}
\begin{tabularx}{\textwidth}{@{}>{\raggedright\arraybackslash}X cccc@{}}
\toprule
\textbf{Panel B (12 multi-seed tasks):} Model & Clean & Jitter 0.5 & AR(1) Drift & Outage (mean) \\
\midrule
\textbf{\miro{}} & $\mbest{0.250 \pm 0.005}$ & $\mbest{0.270 \pm 0.004}$ & $\mbest{0.313 \pm 0.008}$ & $\mbest{0.506 \pm 0.003}$ \\
WorldTS          & \second{$0.278 \pm 0.006$} & $0.473 \pm 0.013$ & $0.437 \pm 0.009$ & $0.834 \pm 0.013$ \\
MixNoise         & $0.288 \pm 0.008$ & \second{$0.351 \pm 0.006$} & \second{$0.351 \pm 0.006$} & \second{$0.530 \pm 0.016$} \\
\bottomrule
\end{tabularx}
\end{table}

\FloatBarrier
\section{Missing Forecasts and Structural Ablations}
\label{app:exp_partial}

\textbf{Protocol.}
Table~\ref{tab:partial_horizon} fixes design choices on five development tasks and evaluates eight held-out tasks without retuning under a shared 22-epoch Stage-2 budget and matched widths per task and seed (Table~\ref{tab:hyperparams}, with compact PJM $d_y{=}128, L_p{=}3$, Rapel $L_p{=}5$, unified wind $d_y{=}48, d_c{=}32, L_p{=}3$ across Sdwpf, and development Energy patch settings). Only the target-gate radius changes ($r{=}0$ same step vs.\ $r{=}3$ within 3 steps) over the same convolutional head; \emph{Early end} averages $25/50/75\%$ observed, \emph{Random gaps} averages $20/50/80\%$ missing, and \emph{All missing} averages all six. On held-out tasks, random-gap MSE falls most on wind ($0.647 \to 0.496$, $-23.3\%$) while the other five tasks retain a $4.0\%$ drop ($0.292 \to 0.281$).

\textbf{Additional baselines, anchoring, and fallback.}
On the five development tasks (with separate autoencoders), \miro{} (Same step, all-missing $0.341$) stays well ahead of mask-trained TimeXer ($0.435$; standard-trained $0.478$) and TiDE ($0.469$; standard-trained $0.592$). Step-wise anchoring also removes the long-tail zero-imputation spike seen under a global scalar mask on Energy ($H{=}360$), cutting $75\%$ early-end MSE from $0.249$ to $0.180$. At missing steps, \miro{} retains $\mathbf{C}^-$ whereas Free+Aux uses a zero slot and excludes those steps from its auxiliary loss; the missing-step covariate ratio therefore reflects both prior anchoring and loss masking (masked-loss \miro{} moves outage MSE from $0.430$ to $0.433$, vs.\ $0.438$ for Free+Aux). Exact outage and deep-gap fallback hold across every run in Tables~\ref{tab:partial_horizon}--\ref{tab:ablation_centered} (Corollary~\ref{cor:fallback}b; latency overhead $\le 0.11$\,ms).

\begin{table}[!htbp]
\centering
\caption{\textbf{Held-out and development missing-forecast comparison across 13 tasks.} Target MSE ($\downarrow$) comparing checking the same step (Same) vs.\ within 3 steps ($\pm 3$) for \miro{} and Free+Aux, alongside the 50\%-gap missing-step covariate MSE ratio (Free+Aux / \miro{} $\uparrow$; \best{red bold}: lowest MSE per block).}
\label{tab:partial_horizon}
\vspace{3pt}
\fontsize{7.2}{8.3}\selectfont
\setlength{\tabcolsep}{1.0pt}
\renewcommand{\arraystretch}{1.05}
\resizebox{\textwidth}{!}{%
\begin{tabular}{@{}l *{16}{c} c@{}}
\toprule
 & \multicolumn{4}{c}{Clean} & \multicolumn{4}{c}{Early end} & \multicolumn{4}{c}{Random gaps} & \multicolumn{4}{c}{All missing} & Cov.\ Ratio \\
\cmidrule(lr){2-5}\cmidrule(lr){6-9}\cmidrule(lr){10-13}\cmidrule(lr){14-17}\cmidrule(l){18-18}
 & \multicolumn{2}{c}{\miro{}} & \multicolumn{2}{c}{Free+Aux} & \multicolumn{2}{c}{\miro{}} & \multicolumn{2}{c}{Free+Aux} & \multicolumn{2}{c}{\miro{}} & \multicolumn{2}{c}{Free+Aux} & \multicolumn{2}{c}{\miro{}} & \multicolumn{2}{c}{Free+Aux} & Free+Aux / \\
Task & Same & \textbf{$\pm 3$} & Same & $\pm 3$ & Same & \textbf{$\pm 3$} & Same & $\pm 3$ & Same & \textbf{$\pm 3$} & Same & $\pm 3$ & Same & \textbf{$\pm 3$} & Same & $\pm 3$ & \miro{} ($\pm 3$) \\
\midrule
\multicolumn{18}{@{}l}{\rule{0pt}{8.0pt}\textit{Held-out tasks (8 tasks; hyperparameters frozen on development tasks)}} \\
BE ($H{=}360$)      & \best{0.425} & 0.443 & 0.431 & 0.434 & \best{0.502} & 0.513 & 0.510 & 0.512 & 0.489 & 0.486 & 0.500 & \best{0.476} & 0.496 & 0.499 & 0.505 & \best{0.494} & $2.41\times$ \\
DE ($H{=}24$)       & 0.219 & \best{0.216} & \best{0.216} & 0.220 & 0.352 & 0.333 & 0.353 & \best{0.332} & 0.315 & \best{0.273} & 0.314 & 0.274 & 0.333 & \best{0.303} & 0.334 & \best{0.303} & $7.43\times$ \\
NP ($H{=}24$)       & \best{0.157} & 0.158 & 0.163 & 0.160 & 0.206 & \best{0.199} & 0.208 & 0.200 & 0.193 & \best{0.170} & 0.194 & 0.172 & 0.199 & \best{0.184} & 0.201 & 0.186 & $2.35\times$ \\
PJM ($H{=}24$)      & 0.059 & 0.059 & \best{0.058} & \best{0.058} & 0.070 & \best{0.068} & 0.070 & 0.069 & 0.067 & \best{0.062} & 0.067 & 0.064 & 0.068 & \best{0.065} & 0.069 & 0.066 & $8.62\times$ \\
Rapel ($H{=}30$)    & 0.327 & \best{0.324} & 0.336 & 0.339 & 0.398 & \best{0.396} & \best{0.396} & 0.400 & 0.398 & 0.411 & \best{0.396} & 0.421 & 0.398 & 0.404 & \best{0.396} & 0.410 & $1.04\times$ \\
Sdwpfh1 ($H{=}360$) & \best{0.301} & 0.308 & 0.308 & 0.328 & \best{0.601} & 0.609 & 0.612 & 0.634 & 0.593 & \best{0.476} & 0.604 & 0.488 & 0.597 & \best{0.542} & 0.608 & 0.561 & $1.10\times$ \\
Sdwpfh2 ($H{=}360$) & 0.328 & 0.323 & 0.317 & \best{0.316} & 0.724 & 0.734 & \best{0.695} & 0.702 & 0.710 & 0.531 & 0.687 & \best{0.495} & 0.717 & 0.633 & 0.691 & \best{0.599} & $1.12\times$ \\
Sdwpfm2 ($H{=}360$) & 0.350 & 0.332 & \best{0.318} & 0.333 & 0.687 & \best{0.680} & 0.685 & 0.687 & 0.639 & \best{0.482} & 0.657 & 0.495 & 0.663 & \best{0.581} & 0.671 & 0.591 & $1.06\times$ \\
\midrule
\multicolumn{18}{@{}l}{\rule{0pt}{8.0pt}\textit{Development tasks (5 tasks; shared Stage-1 AEs with Table~\ref{tab:ablation_centered})}} \\
Colbun ($H{=}30$)   & 0.101 & 0.098 & 0.095 & \best{0.092} & 0.170 & 0.160 & 0.171 & \best{0.157} & 0.162 & \best{0.138} & 0.169 & 0.142 & 0.166 & \best{0.149} & 0.170 & 0.150 & $0.94\times$ \\
Energy ($H{=}360$)  & 0.105 & \best{0.103} & 0.107 & 0.108 & 0.154 & \best{0.152} & 0.157 & 0.156 & 0.156 & \best{0.145} & 0.163 & 0.149 & 0.155 & \best{0.149} & 0.160 & 0.153 & $3.19\times$ \\
FR ($H{=}24$)       & 0.290 & 0.291 & 0.290 & \best{0.288} & 0.319 & \best{0.316} & 0.321 & \best{0.316} & 0.313 & \best{0.302} & 0.316 & 0.307 & 0.316 & \best{0.309} & 0.319 & 0.312 & $7.57\times$ \\
FR ($H{=}360$)      & 0.419 & 0.419 & \best{0.413} & 0.416 & 0.474 & 0.476 & \best{0.470} & 0.474 & 0.461 & \best{0.448} & 0.458 & 0.449 & 0.467 & \best{0.462} & 0.464 & \best{0.462} & $2.53\times$ \\
Sdwpfm1 ($H{=}360$) & \best{0.309} & 0.321 & 0.314 & 0.333 & 0.620 & \best{0.616} & 0.626 & 0.632 & 0.582 & \best{0.419} & 0.586 & 0.440 & 0.601 & \best{0.517} & 0.606 & 0.536 & $1.06\times$ \\
\midrule
Development Mean (5) & 0.245 & 0.247 & \best{0.244} & 0.247 & 0.347 & \best{0.344} & 0.349 & 0.347 & 0.335 & \best{0.290} & 0.339 & 0.298 & 0.341 & \best{0.317} & 0.344 & 0.322 & \textbf{3.06$\times$} \\
\textbf{Held-Out Mean (8)} & 0.271 & 0.271 & \best{0.268} & 0.274 & 0.442 & \best{0.441} & \best{0.441} & 0.442 & 0.426 & \best{0.361} & 0.427 & \best{0.361} & 0.434 & \best{0.401} & 0.434 & \best{0.401} & \textbf{3.14$\times$} \\
All-Task Mean (13) & 0.261 & 0.261 & \best{0.259} & 0.264 & 0.406 & \best{0.404} & 0.406 & 0.406 & 0.391 & \best{0.334} & 0.393 & 0.336 & 0.398 & \best{0.369} & 0.399 & 0.371 & \textbf{3.11$\times$} \\
Non-Wind Mean (9) & \best{0.233} & 0.235 & 0.234 & 0.235 & 0.294 & \best{0.290} & 0.295 & 0.291 & 0.284 & \best{0.271} & 0.286 & 0.273 & 0.289 & \best{0.280} & 0.291 & 0.282 & \textbf{4.01$\times$} \\
\midrule
\multicolumn{18}{@{}l}{\rule{0pt}{8.0pt}\textit{Global scalar-mask reference (\miro{} Scalar mask; shared Stage-1 AEs on held-out 8)}} \\
Scalar mask (Held-Out 8) & \multicolumn{4}{c}{0.275} & \multicolumn{4}{c}{0.435} & \multicolumn{4}{c}{0.361 ($p{=}0.945$ vs.\ $\pm 3$)} & \multicolumn{4}{c}{0.398} & -- \\
Scalar mask (All-Task 13)\rule[-2.4pt]{0pt}{0pt} & \multicolumn{4}{c}{0.264} & \multicolumn{4}{c}{0.405} & \multicolumn{4}{c}{0.345 ($p{=}0.216$ vs.\ $\pm 3$)} & \multicolumn{4}{c}{0.375} & -- \\
\bottomrule
\end{tabular}}\par\vspace{2.5pt}
\begin{minipage}{\textwidth}\scriptsize
\textbf{Paired tests and non-overlapping windows:} Exact two-sided Wilcoxon tests for \miro{} ($\pm 3$ vs.\ Same): random gaps $p{=}0.0391$ on held-out 8 and $p{=}0.0034$ on all 13 ($p{=}0.0034$ on non-overlapping random gaps; $p{=}0.0061$ on non-overlapping all-missing MSE, which drops from $0.390$ to $0.358$, and $0.421 \to 0.386$ on held-out 8). Comparing \miro{} vs.\ Free+Aux ($\pm 3$) on all-13 random gaps gives $p{=}0.1099$ for target MSE and $p{=}0.0171$ for 50\%-gap missing-step covariate MSE (pooled $1.648$ vs.\ $1.858$). All-13 target Prior ($m{=}0$) MSE is $0.528$--$0.533$.
\end{minipage}
\end{table}

\textbf{Centered zero-discrepancy structural ablation.}
Table~\ref{tab:ablation_centered} compares \miro{} and Free+Aux against two centered zero-discrepancy heads on the five development tasks (shared Stage-1 autoencoders per task and seed): \emph{Centered (Same step)} subtracts $\Psi(\mathbf{Y}^-, \mathbf{C}^-, \mathbf{0})$ under the same-step target gate to enforce $\mathbf{Y}^+(\mathbf{O}{=}\mathbf{C}^-){\equiv}\mathbf{Y}^-$, while \emph{Centered (ungated)} removes the target gate ($g_h{\equiv}1$) while keeping centering. Enforcing exact zero-discrepancy equality matches Prior ($m{=}0$) identically at $\mathbf{O}{=}\mathbf{C}^-$, whereas \miro{} (Within 3 steps) leads under random gaps ($0.2903$ vs.\ $0.3006$) without dual head evaluation, while \emph{Centered (ungated)} slightly leads under early end ($0.3432$ vs.\ $0.3441$).

\begin{table}[!htbp]
\centering
\caption{\textbf{Centered zero-discrepancy structural ablation across the five development tasks.} All variants share identical Stage-1 autoencoders per task and seed (best in \best{red bold}, second-best in \second{blue underlined} per column).}
\label{tab:ablation_centered}
\vspace{3pt}
\footnotesize
\setlength{\tabcolsep}{0pt}
\renewcommand{\arraystretch}{1.10}
\begin{tabular*}{\textwidth}{@{\extracolsep{\fill}}l *{8}{c}@{}}
\toprule
 & \multicolumn{5}{c}{Full-Horizon Target MSE $\downarrow$} & \multicolumn{3}{c@{}}{Missing-Forecast Target MSE $\downarrow$} \\
\cmidrule(lr){2-6}\cmidrule(l){7-9}
\rule{0pt}{9.5pt}Variant (5 Dev.\ Tasks) & Clean & Jitter 0.5 & AR(1) Drift & Prior ($m{=}0$) & $\mathbf{O}{=}\mathbf{C}^-$ & Early end & Random gaps & All missing \\
\midrule
\miro{} (Same step)                & \second{0.2447} & 0.2596 & 0.2962 & 0.4290 & \best{0.4104} & 0.3474 & 0.3346 & 0.3410 \\
\textbf{\miro{} (Within 3 steps)}  & 0.2466 & \second{0.2595} & 0.2962 & 0.4272 & \second{0.4149} & \second{0.3441} & \best{0.2903} & \best{0.3172} \\
Centered (Same step)               & 0.2488 & 0.2618 & 0.3001 & \second{0.4246} & 0.4246 & 0.3459 & 0.3318 & 0.3388 \\
Centered (ungated)                 & 0.2492 & 0.2614 & 0.2990 & \best{0.4245} & 0.4245 & \best{0.3432} & 0.3006 & \second{0.3219} \\
\midrule
Free+Aux (Same step)               & \best{0.2439} & \best{0.2594} & \best{0.2911} & 0.4324 & 0.4151 & 0.3490 & 0.3386 & 0.3438 \\
Free+Aux (Within 3 steps)          & 0.2473 & 0.2604 & \second{0.2939} & 0.4322 & 0.4205 & 0.3471 & \second{0.2976} & 0.3223 \\
\bottomrule
\end{tabular*}
\end{table}

\FloatBarrier
\section{Controlled Mechanism Ablations}
\label{app:attribution}

This appendix details the controlled mechanism experiments behind RQ4 (Table~\ref{tab:attribution}). Three empty-input tests probe distinct regimes: (i)~\emph{full outage} ($m{=}0$), verifying exact prior fallback ($\widehat{\mathbf{y}}^+{\equiv}\widehat{\mathbf{y}}^-$); (ii)~\emph{predicted covariates as input} ($m{=}1, \mathbf{O}{=}\mathbf{C}^-$), testing zero-discrepancy response with the revision branch open; and (iii)~\emph{zeroed post-encoding forecast slot} ($\mathbf{O}_{\mathrm{slot}}{=}\mathbf{0}, m{=}1$), isolating external forecast content from opening the revision branch.

\subsection{Post-Encoding \texorpdfstring{$2{\times}2$}{2x2} Factorial and Fixed-Weight Substitutions}
\label{app:exp_shared_prior}

\textbf{Fixed-weight input substitutions.}
Holding weights, windows, and $\mathbf{r}_{\mathrm{rel}}$ fixed across all 48 numerical checkpoints (24 tasks), external forecast content accounts for $94.1\%$ clean, $93.4\%$ jitter, and $91.4\%$ drift gains over $\mathbf{O}{=}\mathbf{C}^-$ ($0.481$ vs.\ $0.494$ explicit $m{=}0$ outage and $0.298/0.345$ with $\mathbf{O}$); masking $\mathbf{e}{\leftarrow}\mathbf{0}$ inside $f_R$ degrades jitter to $0.335$ and drift to $0.691$. Explicit $m{=}0$ averages $0.494$ vs.\ $0.505$ for \emph{Outage (mean)}, as 64-bit training means leave $>10^{-6}$ residuals against 32-bit standardized wind inputs ($0.811$ vs.\ $0.846$; non-wind matches at $0.335$). On MMSP solar (15 meteorological channels), explicit $m{=}0$ gives $0.082$ nMSE, $\mathbf{O}{=}\mathbf{C}^-$ gives $0.089$, clean $\mathbf{O}$ gives $0.056$, and masking $\mathbf{e}{\leftarrow}\mathbf{0}$ under jitter degrades nMSE on all three seeds ($0.0594 \to 0.0605$, cutting gain contraction by ${\approx}65\%$ as $\bar{k}$ rises $0.951 \to 0.983$).

\textbf{Frozen-prior fusion interfaces.}
Freezing a shared prior ($m{=}0$ prior $0.421 \pm 0.005$) and training capacity-matched heads ($191.9\text{k}$ mean params) confirms reading $\mathbf{C}^-$ beats direct conditioning ($0.264/0.279/0.313$ Clean/Jitter/Drift) under free fusion ($\mathbf{0.254/0.264/0.303}$) and prior-anchored updating ($0.258/0.273/0.312$ with $+\mathbf{C}^+$ loss; $0.260/0.270/0.310$ without).

\textbf{Post-encoding $2{\times}2$ factorial.}
Table~\ref{tab:factorial_2x2} isolates the value of $\mathbf{C}^-$ using equal-architecture $10.5\text{k}$-param gates ($\mathbf{c}_{\mathrm{slot},h} \in \{\mathbf{0}, \mathbf{c}_h^-\}$, $\mathbf{o}_{\mathrm{slot},h} \in \{\mathbf{0}, \mathbf{o}_h\}$, $\mathbf{r}_{\mathrm{rel}}{=}\mathbf{0}, m{=}1$), zeroing slots post-encoding to preserve RevIN statistics. The shared prefilter is trained on synthetic corruptions and frozen alongside the prior, so clean-only training applies strictly to the four factorial revision heads. Clean-trained heads give positive clean interaction yet reverse under unseen noise ($-0.0512$ jitter, $-0.4277$ drift, led by Sdwpfm1 $H{=}360$), showing that corruption-aware training is needed for noisy interaction. Across all five day-ahead electricity markets at $H{=}24$ (shared prior $0.2891 \pm 0.0007$), reading $\mathbf{C}^-$ lowers target MSE with external forecasts on four of five markets ($0.2261 \to 0.2216$), with a mean interaction of $+0.0021 \pm 0.0010$.

We extend the same clean-trained protocol to all seven remaining $H{=}360$ benchmark tasks (four remaining electricity markets plus three wind farms, 21 runs; exact $0.0$ outage and placeholder-leak diffs). On the four held-out markets, interaction averages $+0.0158 \pm 0.0066$ (positive on all three seeds), and all four markets lower target MSE with external forecasts ($0.3707 \to 0.3594$). Combined with FR, the paired five-market interaction rises from $+0.0021$ at $H{=}24$ to $+0.0215$ at $H{=}360$, increasing in four of five markets with DE as the exception. On the three held-out wind farms, Sdwpfm2 replicates strong positive interaction ($+0.0474$), whereas the two smaller hourly wind series (Sdwpfh1 and Sdwpfh2) show negative target-MSE gains with external forecasts and larger seed variance. Across all ten $H{=}360$ benchmark tasks, interaction averages $+0.0203 \pm 0.0120$ (positive on eight tasks and all three seeds; exact two-sided Wilcoxon $p{=}0.0195$).

\begin{table}[!htbp]
\centering
\caption{\textbf{Post-encoding $2{\times}2$ frozen-prior factorial ($\mathbf{C}^- \times \mathbf{O}$).} Shared $m{=}0$ priors ($0.421 \pm 0.005$ primary five-task block; $0.289 \pm 0.001$ five markets at $H{=}24$; $0.731 \pm 0.009$ seven held-out $H{=}360$ tasks) with equal-architecture $10.5\text{k}$-param gates ($\mathbf{r}_{\mathrm{rel}}{=}\mathbf{0}, m{=}1$); gains measure $\text{No-}\mathbf{C}^- - \text{With-}\mathbf{C}^-$ and $I = \Delta_{\mathrm{ext}} - \Delta_{\mathrm{zeroed}}$ (\best{red bold}: lower MSE per pair; \textbf{bold}: positive $I$ per task or on at least $75\%$ of tasks for group means).}
\label{tab:factorial_2x2}
\vspace{2pt}
\fontsize{7.2}{8.2}\selectfont
\setlength{\tabcolsep}{1.7pt}
\renewcommand{\arraystretch}{1.02}
\resizebox{\textwidth}{!}{%
\begin{tabular}{@{}lc cc cc cc cc@{}}
\toprule
\rule[-2.4pt]{0pt}{10.0pt} & & \multicolumn{2}{c}{Zeroed Slot ($\mathbf{O}_{\mathrm{slot}}{=}\mathbf{0}$)} & \multicolumn{2}{c}{External Forecast ($\mathbf{O}$)} & \multicolumn{2}{c}{Gain from $\mathbf{C}^- \uparrow$} & \multicolumn{2}{c@{}}{Interaction $I \uparrow$} \\
\cmidrule(lr){3-4}\cmidrule(lr){5-6}\cmidrule(lr){7-8}\cmidrule(l){9-10}
\rule[-2.6pt]{0pt}{10.8pt}Task / Regime & $H$ & No $\mathbf{C}^-$ & With $\mathbf{C}^-$ & No $\mathbf{C}^-$ & With $\mathbf{C}^-$ & Zeroed & External & Full & Non-Overlap \\
\midrule
\multicolumn{10}{@{}l}{\rule{0pt}{8.2pt}\textit{Primary clean-trained $2{\times}2$ factorial (all 4 conditions trained on clean streams; $\mathbf{r}_{\mathrm{rel}}{=}\mathbf{0}, m{=}1$)}} \\
Colbun  & 30  & 0.1811 & \best{0.1783} & 0.0981 & \best{0.0978} & $+0.0028$ & $+0.0003$ & $-0.0025 {\pm} 0.0044$ & $\mathbf{+0.0036}$ \\
Energy  & 360 & \best{0.2082} & 0.2148 & 0.1343 & \best{0.1124} & $-0.0066$ & $+0.0219$ & $\mathbf{+0.0285 {\pm} 0.0035}$ & $\mathbf{+0.0478}$ \\
FR      & 24  & 0.3127 & \best{0.3079} & 0.2850 & \best{0.2766} & $+0.0048$ & $+0.0084$ & $\mathbf{+0.0036 {\pm} 0.0033}$ & $\mathbf{+0.0050}$ \\
FR      & 360 & \best{0.5142} & 0.5179 & 0.4775 & \best{0.4371} & $-0.0037$ & $+0.0404$ & $\mathbf{+0.0441 {\pm} 0.0327}$ & $\mathbf{+0.0507}$ \\
Sdwpfm1 & 360 & \best{0.8706} & 0.8849 & 0.3609 & \best{0.3496} & $-0.0143$ & $+0.0113$ & $\mathbf{+0.0256 {\pm} 0.0209}$ & $\mathbf{+0.0393}$ \\
\midrule
\textbf{Clean / Clean (primary)}\rule[-2.4pt]{0pt}{0pt} & -- & \best{0.4174} & 0.4208 & 0.2712 & \best{0.2547} & $-0.0034 {\pm} 0.0015$ & $+0.0165 {\pm} 0.0035$ & $\mathbf{+0.0198 {\pm} 0.0036}$ & $\mathbf{+0.0293 {\pm} 0.0086}$ \\
\midrule
\multicolumn{10}{@{}l}{\rule{0pt}{8.2pt}\textit{Out-of-distribution stress evaluation of clean-trained heads (reversal led by \textup{Sdwpfm1} $H{=}360$)}} \\
Clean / Jitter 0.5 & -- & \best{0.4174} & 0.4208 & \best{0.4554} & 0.5100 & $-0.0034 {\pm} 0.0015$ & $-0.0546 {\pm} 0.0791$ & $-0.0512 {\pm} 0.0776$ & $-0.0223 {\pm} 0.0639$ \\
Clean / AR(1) Drift & -- & \best{0.4174} & 0.4208 & \best{1.4378} & 1.8689 & $-0.0034 {\pm} 0.0015$ & $-0.4311 {\pm} 0.5129$ & $-0.4277 {\pm} 0.5114$ & $-0.3889 {\pm} 0.4627$ \\
\midrule
\multicolumn{10}{@{}l}{\rule{0pt}{8.2pt}\textit{Secondary stress-trained factorial without outage ($55\%$ clean / $30\%$ jitter / $15\%$ drift / $0\%$ outage)}} \\
Stress / Clean       & -- & \best{0.4174} & 0.4208 & 0.2689 & \best{0.2567} & $-0.0034 {\pm} 0.0015$ & $+0.0122 {\pm} 0.0170$ & $+0.0156 {\pm} 0.0183$ & $\mathbf{+0.0267 {\pm} 0.0152}$ \\
Stress / Jitter 0.5  & -- & \best{0.4174} & 0.4208 & 0.2862 & \best{0.2728} & $-0.0034 {\pm} 0.0015$ & $+0.0134 {\pm} 0.0152$ & $+0.0168 {\pm} 0.0165$ & $\mathbf{+0.0307 {\pm} 0.0146}$ \\
Stress / AR(1) Drift & -- & \best{0.4174} & 0.4208 & 0.3205 & \best{0.3045} & $-0.0034 {\pm} 0.0015$ & $+0.0160 {\pm} 0.0256$ & $+0.0193 {\pm} 0.0270$ & $\mathbf{+0.0327 {\pm} 0.0247}$ \\
\midrule
\multicolumn{10}{@{}l}{\rule{0pt}{8.2pt}\textit{Five day-ahead electricity markets at $H{=}24$ (clean-trained; shared $m{=}0$ prior $0.2891 \pm 0.0007$; \textup{FR} $H{=}24$ shared above)}} \\
NP      & 24  & 0.2210 & \best{0.2128} & 0.1787 & \best{0.1722} & $+0.0082$ & $+0.0065$ & $-0.0018 {\pm} 0.0008$ & $-0.0082$ \\
PJM     & 24  & 0.0727 & \best{0.0705} & 0.0579 & \best{0.0577} & $+0.0023$ & $+0.0002$ & $-0.0021 {\pm} 0.0016$ & $-0.0034$ \\
BE      & 24  & \best{0.3589} & 0.3634 & \best{0.3321} & 0.3346 & $-0.0045$ & $-0.0024$ & $\mathbf{+0.0020 {\pm} 0.0020}$ & $\mathbf{+0.0052}$ \\
FR      & 24  & 0.3127 & \best{0.3079} & 0.2850 & \best{0.2766} & $+0.0048$ & $+0.0084$ & $\mathbf{+0.0036 {\pm} 0.0033}$ & $\mathbf{+0.0050}$ \\
DE      & 24  & 0.4101 & \best{0.4090} & 0.2769 & \best{0.2672} & $+0.0012$ & $+0.0097$ & $\mathbf{+0.0085 {\pm} 0.0016}$ & $\mathbf{+0.0084}$ \\
\midrule
\textbf{5-Market Mean ($H{=}24$)}\rule[-2.4pt]{0pt}{0pt} & 24 & 0.2751 & \best{0.2727} & 0.2261 & \best{0.2216} & $+0.0024 {\pm} 0.0011$ & $+0.0045 {\pm} 0.0008$ & $+0.0021 {\pm} 0.0010$ & $+0.0014 {\pm} 0.0028$ \\
\midrule
\multicolumn{10}{@{}l}{\rule{0pt}{8.2pt}\textit{Seven held-out long-horizon tasks at $H{=}360$ (clean-trained; all remaining $H{=}360$ benchmark tasks; $m{=}0$ prior $0.7307 \pm 0.0087$)}} \\
NP      & 360 & \best{0.5923} & 0.6130 & 0.4528 & \best{0.4292} & $-0.0207$ & $+0.0236$ & $\mathbf{+0.0444 {\pm} 0.0117}$ & $\mathbf{+0.0503}$ \\
PJM     & 360 & 0.1902 & \best{0.1889} & 0.1262 & \best{0.1212} & $+0.0013$ & $+0.0049$ & $\mathbf{+0.0036 {\pm} 0.0070}$ & $\mathbf{+0.0002}$ \\
BE      & 360 & \best{0.5401} & 0.5465 & 0.4805 & \best{0.4687} & $-0.0064$ & $+0.0118$ & $\mathbf{+0.0181 {\pm} 0.0208}$ & $\mathbf{+0.0374}$ \\
DE      & 360 & 0.8016 & \best{0.7938} & 0.4234 & \best{0.4184} & $+0.0078$ & $+0.0050$ & $-0.0028 {\pm} 0.0141$ & $-0.0133$ \\
Sdwpfm2 & 360 & \best{0.9911} & 1.0165 & 0.4289 & \best{0.4069} & $-0.0253$ & $+0.0221$ & $\mathbf{+0.0474 {\pm} 0.0566}$ & $\mathbf{+0.0441}$ \\
Sdwpfh1 & 360 & 0.9271 & \best{0.9245} & \best{0.3692} & 0.3842 & $+0.0026$ & $-0.0150$ & $-0.0175 {\pm} 0.0378$ & $-0.0430$ \\
Sdwpfh2 & 360 & \best{1.1272} & 1.1532 & \best{0.4590} & 0.4734 & $-0.0260$ & $-0.0144$ & $\mathbf{+0.0116 {\pm} 0.0228}$ & $-0.0104$ \\
\midrule
\textbf{4-Market Held-Out ($H{=}360$)} & 360 & \best{0.5310} & 0.5355 & 0.3707 & \best{0.3594} & $-0.0045 {\pm} 0.0059$ & $+0.0113 {\pm} 0.0034$ & $\mathbf{+0.0158 {\pm} 0.0066}$ & $\mathbf{+0.0186 {\pm} 0.0120}$ \\
\textbf{7-Task Held-Out ($H{=}360$)}   & 360 & \best{0.7385} & 0.7480 & 0.3914 & \best{0.3860} & $-0.0095 {\pm} 0.0107$ & $+0.0054 {\pm} 0.0090$ & $+0.0150 {\pm} 0.0152$ & $+0.0093 {\pm} 0.0171$ \\
\textbf{All 5 Markets ($H{=}360$)}     & 360 & \best{0.5277} & 0.5320 & 0.3921 & \best{0.3749} & $-0.0043 {\pm} 0.0052$ & $+0.0172 {\pm} 0.0075$ & $\mathbf{+0.0215 {\pm} 0.0117}$ & $\mathbf{+0.0251 {\pm} 0.0171}$ \\
\textbf{All 10 Benchmark ($H{=}360$)}\rule[-2.4pt]{0pt}{0pt} & 360 & \best{0.6763} & 0.6854 & 0.3713 & \best{0.3601} & $-0.0091 {\pm} 0.0074$ & $+0.0112 {\pm} 0.0064$ & $\mathbf{+0.0203 {\pm} 0.0120}$ & $+0.0203 {\pm} 0.0135$ \\
\bottomrule
\end{tabular}}\par\vspace{2.0pt}
\begin{minipage}{\textwidth}\scriptsize
\textbf{Consistency across seeds and non-overlapping windows:} In the primary five-task block, interaction $I$ is positive on all three seeds (four of five tasks in full windows; all five in non-overlapping windows), while zeroed-slot gains are negative on every seed. Across the five day-ahead markets ($H{=}24$), target MSE with external forecasts drops on four of five markets and all three seeds, and $I$ stays positive on all three seeds (two of three on non-overlapping windows). Across the seven held-out $H{=}360$ tasks, the four held-out markets lower target MSE with external forecasts on all four markets and show positive $I$ on all three seeds (full and non-overlapping); combined with \textup{FR}, \textup{Energy}, and \textup{Sdwpfm1}, all ten $H{=}360$ benchmark tasks average $I{=}{+}0.0203$ (positive on $8/10$ tasks and all three seeds, exact two-sided Wilcoxon $p{=}0.0195$).
\end{minipage}
\end{table}

\subsection{Internal Covariate Semantics, Offline Replacement, and Decomposition}
\label{app:exp_cpost}

\textbf{Unified 60-run setup and Free behavior.}
Table~\ref{tab:cpost_study} expands Table~\ref{tab:attribution}B on the unified 60-run grid trained from shared Stage-1 autoencoders and synchronized noise. All models share the predicted-covariate loss $0.25\,\mathcal{L}_{c^-}$. For auxiliary state supervision, Free+Aux applies $+0.200\,\mathcal{L}_{\mathrm{post},c}$ only on available steps ($m{=}1$), whereas \miro{} applies it on all steps including outages ($m{=}0$) where $\mathbf{C}^+{\equiv}\mathbf{C}^-$. Without $\mathcal{L}_{\mathrm{post},c}$, explicit updating still achieves lower outage MSE than Free ($0.430$ vs.\ $0.433$), compared with $0.428$ vs.\ $0.434$ with $\mathcal{L}_{\mathrm{post},c}$. In Panel~A, Free feeds $[\mathbf{Y}^-, \boldsymbol{\Gamma}{\odot}\mathbf{O}_m, m\mathbf{C}^-]$ with step-wise sigmoid gate $\boldsymbol{\Gamma}_h$ and no $\mathbf{C}^+$ supervision. Its decoded covariate MSE rises to $1.133$ under jitter ($0.241$ excluding spiky Colbun), and directly replacing the gated slot with clean covariate encodings $\mathbf{C}^*$ (holding $g_h$ fixed) degrades target MSE on all five tasks ($0.259 \to 0.352$); target MSE returns to $0.256$ only when $\mathbf{C}^*$ is rescaled by Free's noisy gate (\emph{Gated $\mathbf{C}^*$}).

\textbf{Supervised state alignment and paired edits.}
Adding $\mathbf{C}^+$ supervision keeps frozen-decoder error near the $0.001$ autoencoder floor so clean-state replacement improves target MSE on all five tasks for \emph{both} Free+Aux ($0.239$) and \miro{} ($0.237$). For \miro{}, clean-state replacement uses paired $(\mathbf{C}^*, \mathbf{C}^*{-}\mathbf{C}^-)$ edits to keep $\mathbf{C}^+ - \Delta\mathbf{C} = \mathbf{C}^-$ consistent. Replacing $\mathbf{C}^+$ alone raises five-task target MSE to $0.260$ under jitter and $0.314$ under drift (vs.\ $0.237$ paired). Under drift, Sdwpfm1 rises from $0.449$ to $0.581$ for $\mathbf{C}^*$-only (and $2.118$ for $\Delta\mathbf{C}$-only) before dropping to $0.292$ paired, while the four non-wind tasks move $0.259 \to 0.248 \to 0.224$.

\textbf{Prior anchoring and target-MSE decomposition.}
Under the same $+0.200\,\mathcal{L}_{\mathrm{post},c}$ weight, prior anchoring lowers noisy decoded covariate MSE below both Free+Aux ($0.113$ vs.\ $0.125$ jitter; $0.136$ vs.\ $0.149$ drift) and \miro{}'s pre-update $D_c(\mathbf{O})$ ($0.124/0.183$). During $m{=}0$ outages, prior anchoring keeps $\mathbf{C}^+{\equiv}\mathbf{C}^-$ directly decodable (non-Colbun MSE $0.411$ vs.\ $0.795$ for Free+Aux's zeroed slot $D_c(\mathbf{0})$, narrowing to $0.413$ if Free+Aux is routed separately to $D_c(\mathbf{C}^-)$). For a fixed model with no-forecast error $\mathcal{E}_{\mathrm{base}}$ and condition-$\kappa$ error $\mathcal{E}_\kappa$, defining \emph{revision benefit} $\mathcal{B}_\kappa = \mathcal{E}_{\mathrm{base}} - \mathcal{E}_\kappa$ splits any paired system gap on identical windows into prior-accuracy and revision-benefit gaps:
\begin{equation}
\mathcal{E}^{(1)}_{\kappa} - \mathcal{E}^{(2)}_{\kappa} = \bigl(\mathcal{E}^{(1)}_{\mathrm{base}} - \mathcal{E}^{(2)}_{\mathrm{base}}\bigr) + \bigl(\mathcal{B}^{(2)}_{\kappa} - \mathcal{B}^{(1)}_{\kappa}\bigr).
\label{eq:accounting}
\end{equation}
Applying Equation~\eqref{eq:accounting} in Panel~B shows that Sdwpfm1 ($H{=}360$) accounts for $78.4\%$ of \miro{}'s net prior gain over Free+Aux ($0.881$ vs.\ $0.906$) and $84.2\%$ of its net drift gap ($0.449$ vs.\ $0.402$), while \miro{} edges Free+Aux across the four non-wind tasks under jitter ($0.236$ vs.\ $0.238$).

\begin{table}[!htbp]
\centering
\caption{\textbf{Covariate decoding, offline clean-state replacement, and paired 60-run target decomposition across five tasks.} \textbf{(A)}~Frozen-decoder covariate MSE ($\downarrow$, AE floor $0.001$) and offline target MSE ($\downarrow$) under direct clean-$\mathbf{C}^*$ (paired $(\mathbf{C}^*, \mathbf{C}^*{-}\mathbf{C}^-)$ for \miro{}) and gate-scaled $\mathbf{C}^*$ replacement ($g_h$ fixed; best in \best{red bold}, second-best in \second{blue underlined} per column). \textbf{(B)}~Paired error decomposition $\Delta_{\mathrm{final}} = \Delta_{\mathrm{prior}} + \Delta_{\mathrm{rev}}$ (Eq.~\eqref{eq:accounting}, positive favors \miro{}; \best{red bold}: lower MSE per pair).}
\label{tab:cpost_study}
\vspace{3pt}
\fontsize{7.4}{8.5}\selectfont
\setlength{\tabcolsep}{1.8pt}
\renewcommand{\arraystretch}{1.08}
\resizebox{\textwidth}{!}{%
\begin{tabular}{@{}l c ccc ccc ccc@{}}
\toprule
\rule[-2.4pt]{0pt}{10.0pt} & & \multicolumn{3}{c}{Decoded Cov.\ MSE (5-task / 4 non-Colbun)} & \multicolumn{3}{c}{Jitter 0.5 Target MSE $\downarrow$} & \multicolumn{3}{c@{}}{AR(1) Drift Target MSE $\downarrow$} \\
\cmidrule(lr){3-5}\cmidrule(lr){6-8}\cmidrule(l){9-11}
\rule[-2.4pt]{0pt}{10.5pt}\textbf{Panel A:} Model & $\mathbf{C}^+$ Loss & Clean & Jitter 0.5 & AR(1) Drift & Before & Clean $\mathbf{C}^*$ & Gated $\mathbf{C}^*$ & Before & Clean $\mathbf{C}^*$ & Gated $\mathbf{C}^*$ \\
\midrule
External forecast $D_c(\mathbf{O})$ & -- & \best{0.001} / \best{0.001} & \second{0.124} / \second{0.095} & 0.183 / 0.183 & -- & -- & -- & -- & -- & -- \\
Free ($D_c(\boldsymbol{\Gamma}{\odot}\mathbf{O})$) & \xmark & 1.072 / 0.179 & 1.133 / 0.241 & 1.173 / 0.280 & 0.259 & 0.352\;(0/5) & 0.256 & \second{0.289} & 0.352\;(1/5) & 0.257 \\
Free+Aux ($D_c(\boldsymbol{\Gamma}{\odot}\mathbf{O})$) & \cmark & \second{0.002} / \best{0.001} & 0.125 / 0.097 & \second{0.149} / \second{0.141} & \best{0.255} & \second{0.239}\;(5/5) & \best{0.242} & \best{0.286} & \second{0.239}\;(5/5) & \best{0.245} \\
\textbf{\miro{} ($D_c(\mathbf{C}^+)$)}\rule[-2.2pt]{0pt}{0pt} & \cmark & 0.003 / \second{0.003} & \best{0.113} / \best{0.081} & \best{0.136} / \best{0.125} & \second{0.257} & \best{0.237}\;(5/5) & \second{0.245} & 0.297 & \best{0.237}\;(5/5) & \second{0.246} \\
\bottomrule
\end{tabular}}\par\vspace{6.0pt}
\fontsize{7.4}{8.5}\selectfont
\setlength{\tabcolsep}{3.6pt}
\renewcommand{\arraystretch}{1.08}
\begin{tabularx}{\textwidth}{@{}>{\raggedright\arraybackslash}X ccc@{}}
\toprule
\rule[-2.2pt]{0pt}{10.0pt}\textbf{Panel B:} Paired decomposition ($\Delta_{\mathrm{final}}{=}\Delta_{\mathrm{prior}}{+}\Delta_{\mathrm{rev}}$) & Full Decomposition (5 tasks) & Non-Overlap $\Delta_{\mathrm{final}}$ & 4 Non-Wind Mean (Base vs.\ \miro{}) \\
\midrule
Free vs.\ \miro{} (Clean)           & $+0.0018 = +0.0054 - 0.0036$ & $-0.0028$ & 0.226 vs.\ \best{0.225} \\
Free vs.\ \miro{} (Jitter 0.5)      & $+0.0026 = +0.0054 - 0.0028$ & $-0.0009$ & 0.238 vs.\ \best{0.236} \\
Free vs.\ \miro{} (AR(1) Drift)     & $-0.0075 = +0.0054 - 0.0129$ & $-0.0110$ & \best{0.256} vs.\ 0.259 \\
Free+Aux vs.\ \miro{} (Clean)       & $-0.0027 = +0.0063 - 0.0091$ & $-0.0038$ & 0.226 vs.\ \best{0.225} \\
Free+Aux vs.\ \miro{} (Jitter 0.5)  & $-0.0017 = +0.0063 - 0.0081$ & $-0.0009$ & 0.238 vs.\ \best{0.236} \\
Free+Aux vs.\ \miro{} (AR(1) Drift)\rule[-2.2pt]{0pt}{0pt} & $-0.0111 = +0.0063 - 0.0174$ & $-0.0107$ & \best{0.256} vs.\ 0.259 \\
\bottomrule
\end{tabularx}\par\vspace{2.5pt}
\begin{minipage}{\textwidth}\scriptsize
In Panel~A, parenthetical fractions report tasks improved by clean-$\mathbf{C}^*$ replacement; clean $+1\,\mathrm{SD}$ edit alignment (MAE / Spearman $r_s$): Free $0.488 / 0.731$, Free+Aux $0.103 / 0.906$, \miro{} $0.161 / 0.909$. In Panel~B, terms are rounded independently; Sdwpfm1 ($H{=}360$) accounts for $78.4\%$ of \miro{}'s net prior gain over Free+Aux ($0.881$ vs.\ $0.906$) and $84.2\%$ of its net drift gap ($0.449$ vs.\ $0.402$).
\end{minipage}
\end{table}

\FloatBarrier
\section{Real Solar Weather on MMSP}
\label{app:exp_solar_split}

\textbf{Archived weather evaluation.}
Across all $12{,}610$ archived MMSP solar test windows per seed (expanding Table~\ref{tab:mmsp_clean}), \miro{} achieves $0.056$ nMSE versus $0.082$ for its prior ($-32.1\%$), $0.062$ for matched-rerun WorldTS ($-9.3\%$, vs.\ $0.061$ published in Table~\ref{tab:mmsp_clean}), and $0.061$ for MixNoise ($-8.6\%$). On the top discrepancy quartile ($\bar{\delta} \ge q_{0.75}$, $3{,}153$ windows/seed, $\bar{\delta}{=}1.261$), \miro{} cuts error by $38.9\%$ over its prior ($0.141 \to 0.086$, vs.\ $0.093$ for both WorldTS and MixNoise). Splitting those top-quartile windows \emph{ex post} by realized power error (Figure~\ref{fig:mech}) separates $2{,}187$ windows where WorldTS beats the prior (\miro{} $0.053$, WorldTS $0.053$, MixNoise $0.057$, prior $0.156$) from $966$ windows where the prior is more accurate (\miro{} $0.160$ vs.\ WorldTS $0.182$ and MixNoise $0.175$, yet still trailing its prior $0.106$). Mean update gain rounds to $\bar{k}{=}0.999$ in both subgroups, showing no mean-gain separation between helpful and harmful smooth archived weather forecasts.

\begin{figure}[!htbp]
\centering
\includegraphics[width=\textwidth]{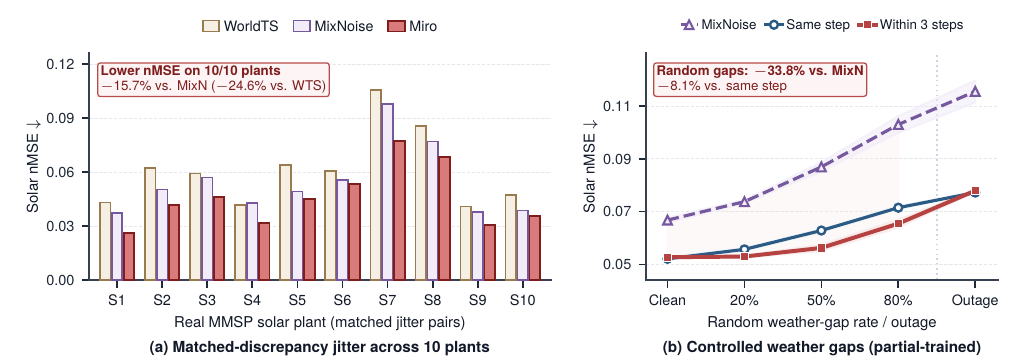}
\caption{\textbf{Per-plant solar jitter resilience and controlled weather-gap degradation.} \textbf{(a)}~Matched-discrepancy jitter ($\sigma{=}0.5$) nMSE across all 10 real MMSP solar plants (Table~\ref{tab:mmsp_stress_matched}B); \miro{} achieves lower three-seed mean nMSE than both baselines at every plant, with pair-count-weighted reductions of $24.6\%$ over WorldTS and $15.7\%$ over MixNoise. \textbf{(b)}~Controlled weather-gap nMSE (mean $\pm$ SD across 3 seeds, partial-trained 14-active-channel protocol, Table~\ref{tab:mmsp_partial}): checking within 3 steps cuts random-gap error by $33.8\%$ vs.\ MixNoise and $8.1\%$ vs.\ same-step gating before converging to the prior at full outage.}
\label{fig:app_solar_10sites}
\end{figure}

\textbf{Controlled perturbations and 1:1 matched pairs.}
Table~\ref{tab:mmsp_stress_matched} details 15-channel meteorological stress and 1:1 discrepancy-matched pairs on the main MMSP models from Table~\ref{tab:mmsp_clean}, whose WorldTS and MixNoise baselines use the upstream ImageConditionedWorldTS backbone ($6.79\text{M}$ parameters). Dropping satellite frames leaves clean nMSE nearly unchanged. In Panel~B, pairing unperturbed windows 1:1 with 15-channel perturbations within each site and chronological half (selecting perturbed candidates whose NWP covariate error exceeds the predicted-covariate error without inspecting future power) confirms gain contraction across all 10 plants under jitter ($\bar{k}: 0.999 \to 0.953$), improving over MixNoise at every plant on three-seed mean nMSE ($0.047$ vs.\ $0.055$ aggregate; Figure~\ref{fig:app_solar_10sites}a) and across both chronological halves ($0.041$ vs.\ $0.047$; $0.057$ vs.\ $0.071$).

\begin{table}[!htb]
\centering
\caption{\textbf{MMSP solar meteorological stress and 1:1 discrepancy-matched pairs (10 sites, 15 meteorological channels).} \textbf{(A)}~Causal nMSE $\pm$ SD ($\downarrow$) on matched reruns (static latitude/longitude unperturbed). \textbf{(B)}~1:1 matched pairs within site and chronological half (rounded three-seed mean pair counts; slashes split unperturbed/perturbed; best in \best{red bold}, second-best in \second{blue underlined} across perturbed nMSE per row).}
\label{tab:mmsp_stress_matched}
\vspace{3pt}
\footnotesize
\setlength{\tabcolsep}{7.8pt}
\renewcommand{\arraystretch}{1.08}
\begin{tabularx}{\textwidth}{@{}>{\raggedright\arraybackslash}X ccc@{}}
\toprule
\textbf{Panel A:} Stress Condition (point nMSE $\downarrow$) & \textbf{\miro{}} & WorldTS & MixNoise \\
\midrule
Clean (archived) & $\mbest{0.056 \pm 0.002}$ & $0.062 \pm 0.001$ & \second{$0.061 \pm 0.006$} \\
NWP Jitter 0.3 (15 ch.) & $\mbest{0.058 \pm 0.002}$ & $0.065 \pm 0.001$ & \second{$0.064 \pm 0.005$} \\
NWP Jitter 0.5 (15 ch.) & $\mbest{0.059 \pm 0.002}$ & $0.075 \pm 0.003$ & \second{$0.067 \pm 0.005$} \\
NWP AR(1) Drift (15 ch.) & $\mbest{0.066 \pm 0.004}$ & $0.072 \pm 0.003$ & \second{$0.069 \pm 0.006$} \\
Empty Images   & $\mbest{0.056 \pm 0.003}$ & $0.063 \pm 0.002$ & \second{$0.061 \pm 0.006$} \\
NWP Outage ($m{=}0$ for \miro{})\rule[-2.6pt]{0pt}{0pt} & $\mbest{0.082 \pm 0.001}$ & $0.469 \pm 0.061$ & \second{$0.096 \pm 0.004$} \\
\bottomrule
\end{tabularx}\par\vspace{6.0pt}
\fontsize{7.4}{8.5}\selectfont
\renewcommand{\arraystretch}{1.08}
\setlength{\tabcolsep}{3.0pt}
\resizebox{\textwidth}{!}{%
\begin{tabular}{@{}llccccccc@{}}
\toprule
\rule{0pt}{9.2pt}\textbf{Panel B:} Matched Pairs (15 ch.) & Scope & Pairs & $\bar{\delta}$ (unpert./pert.) & $\bar{k}$ (unpert./pert.) & Prior ($m{=}0$) nMSE & \textbf{\miro{}} nMSE & WorldTS (pert.) & MixNoise (pert.) \\
\midrule
Jitter 0.5 & All (10 sites) & 2,599 & 1.246 / 1.270 & 0.999 / 0.953 & 0.143 / \second{0.051} & 0.086 / \best{0.047} & 0.062 & 0.055 \\
Jitter 0.5 & First half     & 1,666 & 1.229 / 1.257 & 0.999 / 0.951 & 0.149 / \second{0.045} & 0.090 / \best{0.041} & 0.054 & 0.047 \\
Jitter 0.5 & Second half    & 933   & 1.278 / 1.294 & 0.999 / 0.957 & 0.132 / \second{0.060} & 0.080 / \best{0.057} & 0.077 & 0.071 \\
\midrule
AR(1) Drift & All (10 sites) & 2,356 & 1.190 / 1.238 & 0.999 / 0.995 & 0.135 / \best{0.050} & 0.083 / \second{0.057} & 0.062 & 0.060 \\
AR(1) Drift & First half     & 1,550 & 1.175 / 1.237 & 0.999 / 0.994 & 0.143 / \best{0.042} & 0.086 / \second{0.051} & 0.053 & \second{0.051} \\
AR(1) Drift & Second half    & 805   & 1.220 / 1.242 & 0.999 / 0.995 & 0.121 / \best{0.065} & 0.077 / \second{0.068} & 0.080 & 0.077 \\
\bottomrule
\end{tabular}}
\end{table}

\textbf{Controlled weather gaps.}
Table~\ref{tab:mmsp_partial} and Figure~\ref{fig:app_solar_10sites}b evaluate controlled weather missingness in a separate protocol using shared frozen target autoencoders, the 14-active-channel mask, training-mean fill, and our self-contained direct-conditioning baseline MiroSolarBaseline ($6.70\text{M}$ parameters with cross-channel historical covariate fusion). In this isolated 14-channel protocol, the update gain stays near saturation ($\bar{k}\approx 0.9998$ across regimes), yet \miro{} still achieves substantial accuracy gains while the revision head retains access to both $\mathbf{C}^+$ and $\Delta\mathbf{C}$, preserving $\mathbf{C}^- = \mathbf{C}^+ - \Delta\mathbf{C}$ (Section~\ref{sec:revise_target}). Both standard-trained (zero-shot) and $20\%$ partial-weather-trained models maintain exact $0.0$ outage fallback at matched RTX~5090 latency ($6.07$--$6.12$\,ms, batch size $16$).

\clearpage
\begin{table}[!htb]
\centering
\caption{\textbf{Controlled weather gaps on archived MMSP solar forecasts (14 active meteorological channels).} Causal nMSE $\pm$ SD ($\downarrow$, $H{=}24$, 10 sites) grouped by partial-weather training (\miro{}/Centered $6.99\text{M}$ vs.\ self-contained MiroSolarBaseline WorldTS/MixNoise $6.70\text{M}$ with cross-channel historical fusion, shared frozen target AEs; outage uses $m{=}0$ for \miro{} and training-mean fill for baselines; best in \best{red bold}, second-best in \second{blue underlined} per group).}
\label{tab:mmsp_partial}
\vspace{3pt}
\fontsize{7.4}{8.5}\selectfont
\setlength{\tabcolsep}{2.2pt}
\renewcommand{\arraystretch}{1.08}
\resizebox{\textwidth}{!}{%
\begin{tabular}{@{}l *{7}{c}@{}}
\toprule
Model ($H{=}24$) & Clean & Jitter 0.5 & AR(1) Drift & \begin{tabular}[c]{@{}c@{}}Outage\\($m{=}0$)\end{tabular} & \begin{tabular}[c]{@{}c@{}}Early\\end\end{tabular} & \begin{tabular}[c]{@{}c@{}}Random\\gaps\end{tabular} & \begin{tabular}[c]{@{}c@{}}All\\missing\end{tabular} \\
\midrule
\multicolumn{8}{@{}l}{\rule{0pt}{8.5pt}\textit{Standard training (zero-shot weather-gap evaluation)}} \\
WorldTS & $0.0701\!\pm\!0.0030$ & $0.0815\!\pm\!0.0034$ & $0.0797\!\pm\!0.0032$ & $0.2532\!\pm\!0.0100$ & $0.1633\!\pm\!0.0041$ & $0.1544\!\pm\!0.0045$ & $0.1589\!\pm\!0.0042$ \\
MixNoise & $0.0679\!\pm\!0.0024$ & $0.0766\!\pm\!0.0029$ & $0.0755\!\pm\!0.0024$ & $0.1539\!\pm\!0.0015$ & $0.1127\!\pm\!0.0022$ & $0.1069\!\pm\!0.0028$ & $0.1098\!\pm\!0.0024$ \\
\miro{} (Same step) & \second{$0.0524\!\pm\!0.0010$} & \second{$0.0554\!\pm\!0.0012$} & \second{$0.0596\!\pm\!0.0017$} & $\mbest{0.0789\!\pm\!0.0023}$ & \second{$0.0666\!\pm\!0.0017$} & $0.0655\!\pm\!0.0019$ & \second{$0.0661\!\pm\!0.0018$} \\
\textbf{\miro{} (Within 3 steps)} & $\mbest{0.0523\!\pm\!0.0012}$ & $\mbest{0.0552\!\pm\!0.0013}$ & $\mbest{0.0593\!\pm\!0.0017}$ & $\mbest{0.0789\!\pm\!0.0020}$ & $\mbest{0.0658\!\pm\!0.0016}$ & $\mbest{0.0620\!\pm\!0.0025}$ & $\mbest{0.0639\!\pm\!0.0020}$ \\
Centered (ungated) & $0.0537\!\pm\!0.0011$ & $0.0578\!\pm\!0.0024$ & $0.0615\!\pm\!0.0028$ & \second{$0.0840\!\pm\!0.0081$} & $0.0688\!\pm\!0.0041$ & \second{$0.0635\!\pm\!0.0020$} & \second{$0.0661\!\pm\!0.0030$} \\
\midrule
\multicolumn{8}{@{}l}{\rule{0pt}{8.5pt}\textit{Trained with 20\% partial weather masks (matched 50/50 clean+drop-50 validation selection)}} \\
MixNoise & $0.0668\!\pm\!0.0013$ & $0.0759\!\pm\!0.0014$ & $0.0748\!\pm\!0.0017$ & $0.1156\!\pm\!0.0052$ & $0.0923\!\pm\!0.0032$ & $0.0879\!\pm\!0.0022$ & $0.0901\!\pm\!0.0027$ \\
\miro{} (Same step) & $\mbest{0.0521\!\pm\!0.0006}$ & $\mbest{0.0553\!\pm\!0.0005}$ & $\mbest{0.0596\!\pm\!0.0005}$ & $\mbest{0.0772\!\pm\!0.0004}$ & $0.0655\!\pm\!0.0005$ & \second{$0.0634\!\pm\!0.0007$} & \second{$0.0644\!\pm\!0.0006$} \\
\textbf{\miro{} (Within 3 steps)} & \second{$0.0527\!\pm\!0.0003$} & \second{$0.0560\!\pm\!0.0002$} & $0.0610\!\pm\!0.0004$ & $0.0780\!\pm\!0.0006$ & $\mbest{0.0645\!\pm\!0.0005}$ & $\mbest{0.0582\!\pm\!0.0013}$ & $\mbest{0.0614\!\pm\!0.0009}$ \\
Centered (ungated) & $0.0529\!\pm\!0.0009$ & $0.0564\!\pm\!0.0011$ & \second{$0.0606\!\pm\!0.0016$} & \second{$0.0773\!\pm\!0.0009$} & \second{$0.0646\!\pm\!0.0008$} & $\mbest{0.0582\!\pm\!0.0001}$ & $\mbest{0.0614\!\pm\!0.0004}$ \\
\bottomrule
\end{tabular}}
\end{table}

\FloatBarrier
\section{Backbones, Efficiency, Ablations, and Qualitative Examples}
\label{app:portability}

\textbf{Backbones, efficiency, and module ablations.}
Table~\ref{tab:backbones} (visualized in Figure~\ref{fig:app_24task_backbones}b) evaluates five dynamics backbones on continuous Stage-1 latents across eight numerical tasks (BE, Energy, FR, Sdwpfm1 at $H{=}360$; DE, FR, NP at $H{=}24$; Colbun at $H{=}30$). For latent adaptations ($^\dagger$), ModernTCN$^\dagger$ uses multi-scale depthwise convolutions $\{7,15\}$ and TimeMixer$^\dagger$ uses conv-5 and MA-9 mixing. Across all five backbones, \miro{} adds $0.12\text{M}$--$0.20\text{M}$ parameters (mean $+0.17\text{M}$), and synchronized RTX~5090 inference adds about $1.9\%$ average latency over WorldTS on numerical tasks while running $3.3\%$ faster on solar (Table~\ref{tab:runtime_lomo}A).

\begin{figure}[!htbp]
\centering
\includegraphics[width=\textwidth]{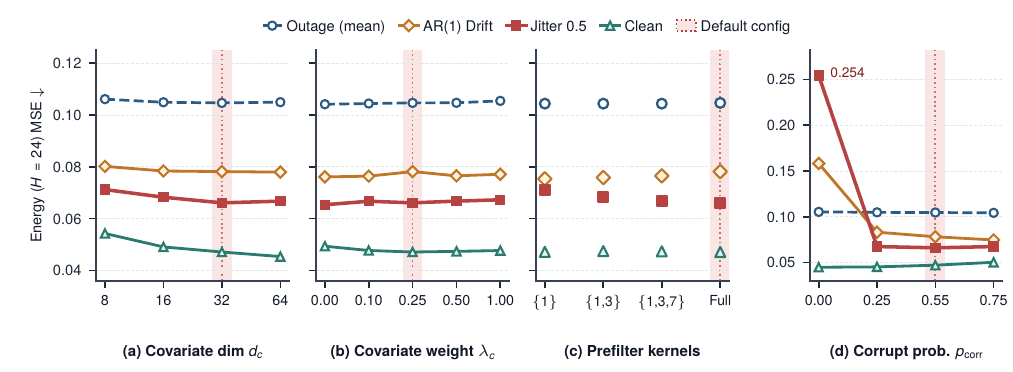}
\caption{\textbf{Four-axis hyperparameter sensitivity on Energy ($H{=}24$, 5 covariates, single seed).} Clean, jitter-0.5, AR(1)-drift, and outage MSE across $d_c$, $\lambda_c$, prefilter kernels (Full$=\{1,3,7,15\}$), and $p_{\mathrm{corr}}$ (shaded: defaults).}
\label{fig:app_sens}
\end{figure}

In Table~\ref{tab:runtime_lomo}B, NoPrior causes the largest MSE increase across every regime ($+0.033$ clean, $+0.034$ jitter, $+0.029$ drift); it is a lighter prefiltered direct control ($-11\%$ mean parameters) omitting $\mathbf{C}^-$, cross-channel mixing, dual-path revision, and covariate supervision, while single-factor $\mathbf{C}^-$ attribution appears in Tables~\ref{tab:attribution}A and~\ref{tab:factorial_2x2}. Collapsing the dual head and withholding innovation $\mathbf{e}$ follow next. In a separate three-seed gain-form comparison on the five development tasks, replacing $\mathbf{k}_h$ with a matched-input sigmoid gain tracks \miro{} closely ($0.242/0.256/0.294$ vs.\ $0.243/0.257/0.295$ for Clean, Jitter, and Drift, matching the logistic identity in Appendix~\ref{app:math_contract}). Omitting $\mathbf{C}^-$ from the revision head degrades all three regimes ($0.249/0.265/0.301$), and withholding innovation $\mathbf{e}$ raises drift MSE to $0.309$ (led by Sdwpfm1). Figure~\ref{fig:app_sens} confirms broad stability across $d_c$, $\lambda_c$, prefilter kernels, and $p_{\mathrm{corr}}$ on Energy ($H{=}24$).

\begin{table}[!htb]
\centering
\caption{\textbf{Five-backbone transfer across eight numerical tasks (single-seed MSE $\downarrow$).} Comparing standard (Std.), per-backbone noise-trained (MixNoise), and \miro{} across four full-horizon conditions ($^\dagger$latent adaptation; best in \best{red bold}, second-best in \second{blue underlined}).}
\label{tab:backbones}
\vspace{3pt}
\footnotesize
\setlength{\tabcolsep}{0pt}
\renewcommand{\arraystretch}{1.08}
\begin{tabular*}{\textwidth}{@{\extracolsep{\fill}}l *{12}{c}@{}}
\toprule
 & \multicolumn{3}{c}{Clean} & \multicolumn{3}{c}{Jitter 0.5} & \multicolumn{3}{c}{AR(1) Drift} & \multicolumn{3}{c@{}}{Outage (mean)} \\
\cmidrule(lr){2-4}\cmidrule(lr){5-7}\cmidrule(lr){8-10}\cmidrule(l){11-13}
Backbone & Std. & MixNoise & \textbf{\miro{}} & Std. & MixNoise & \textbf{\miro{}} & Std. & MixNoise & \textbf{\miro{}} & Std. & MixNoise & \textbf{\miro{}} \\
\midrule
PatchTST     & \second{0.282} & 0.283 & \best{0.248} & 0.494 & \second{0.325} & \best{0.269} & 0.444 & \second{0.333} & \best{0.308} & 0.874 & \second{0.447} & \best{0.426} \\
DLinear      & \second{0.273} & 0.289 & \best{0.258} & 0.519 & \second{0.334} & \best{0.281} & 0.463 & \second{0.346} & \best{0.322} & 0.830 & \second{0.475} & \best{0.453} \\
iTransformer & \second{0.287} & 0.295 & \best{0.267} & 0.499 & \second{0.331} & \best{0.291} & 0.460 & \second{0.344} & \best{0.323} & 0.877 & \second{0.499} & \best{0.431} \\
ModernTCN$^\dagger$ & 0.402 & \second{0.310} & \best{0.275} & 0.615 & \second{0.347} & \best{0.296} & 0.581 & \second{0.356} & \best{0.334} & 1.097 & \second{0.470} & \best{0.454} \\
TimeMixer$^\dagger$ & \second{0.280} & 0.296 & \best{0.265} & 0.462 & \second{0.335} & \best{0.288} & 0.427 & \second{0.342} & \best{0.322} & 0.826 & \second{0.454} & \best{0.441} \\
\midrule
Mean (5)     & 0.305 & \second{0.294} & \best{0.263} & 0.518 & \second{0.334} & \best{0.285} & 0.475 & \second{0.344} & \best{0.322} & 0.901 & \second{0.469} & \best{0.441} \\
\bottomrule
\end{tabular*}
\end{table}

\begin{table}[!htb]
\centering
\caption{\textbf{Inference efficiency (A) and module ablations (B).} \textbf{(A)}~Total model parameters (Stage-1 autoencoders plus Stage-2 dynamics and revision, averaged across the 24-task official WorldTS suite; solar includes online satellite encoding at batch size $32$) and synchronized RTX~5090 latency. \textbf{(B)}~Single-seed point MSE ($\downarrow$) across five development tasks (best in \best{red bold}, second-best in \second{blue underlined} per condition).}
\label{tab:runtime_lomo}
\vspace{3pt}
\footnotesize
\setlength{\tabcolsep}{7.0pt}
\renewcommand{\arraystretch}{1.08}
\begin{tabularx}{\textwidth}{@{}>{\raggedright\arraybackslash}X l c c r r@{}}
\toprule
\rule[-2.4pt]{0pt}{10.0pt}\textbf{Panel A:} Modality & Model & Params (M) & Eval Batch & ms/batch & ms/window \\
\midrule
Numerical (24 tasks) & WorldTS      & 1.04 & 128 / 64 & 89.5 & -- \\
Numerical (24 tasks) & \textbf{\miro{}} & 1.12 & 128 / 64 & 91.2 & -- \\
Solar (MMSP, 10 sites) & WorldTS      & 6.79 & 32 & 63.3 & 1.98 \\
Solar (MMSP, 10 sites) & \textbf{\miro{}}\rule[-2.2pt]{0pt}{0pt} & 6.99 & 32 & 61.2 & 1.91 \\
\bottomrule
\end{tabularx}\par\vspace{6.0pt}
\footnotesize
\setlength{\tabcolsep}{7.0pt}
\renewcommand{\arraystretch}{1.08}
\begin{tabularx}{\textwidth}{@{}>{\raggedright\arraybackslash}X cccc@{}}
\toprule
\rule{0pt}{9.2pt}\textbf{Panel B:} Module Ablation (5 Dev.\ Tasks) & Clean & Jitter 0.5 & AR(1) Drift & Outage (mean) \\
\midrule
\textbf{Full \miro{}}  & \best{0.237} & \best{0.254} & \second{0.289} & \best{0.432} \\
NoPrior (direct control) & 0.270 & 0.288 & 0.318 & 0.460 \\
Single revision head   & 0.248 & 0.263 & 0.304 & 0.450 \\
No innovation $\mathbf{e}$ (roughness only) & 0.245 & 0.261 & 0.299 & \best{0.432} \\
No prefilter smoothing & \second{0.239} & 0.264 & \best{0.288} & \second{0.438} \\
No AE regularizers     & 0.240 & \second{0.255} & 0.294 & 0.443 \\
WorldTS\rule[-2.2pt]{0pt}{0pt} & 0.273 & 0.398 & 0.378 & 0.664 \\
\bottomrule
\end{tabularx}
\end{table}

\FloatBarrier
\subsection{Internal Dynamics, Trajectory Examples, and Scope Notes}
\label{app:limits}

\begin{figure}[!htbp]
\centering
\includegraphics[width=\textwidth]{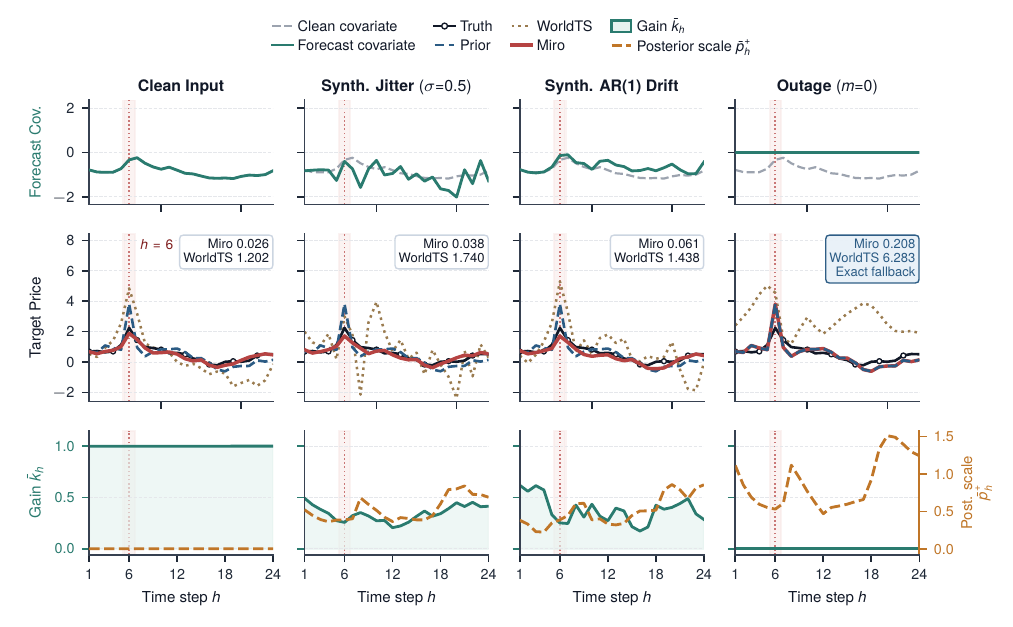}
\caption{\textbf{Step-wise internal dynamics on a representative FR test window ($H{=}24$).} Forecast covariates (top), target revisions (middle), and mean update gain $\bar{k}_h$ with posterior scale $\bar{p}_h^+$ (bottom) across clean, jitter, drift, and outage ($m{=}0$, aligned at $h{=}6$).}
\label{fig:app_microscope}
\end{figure}

\begin{figure}[!htb]
\centering
\includegraphics[width=\textwidth]{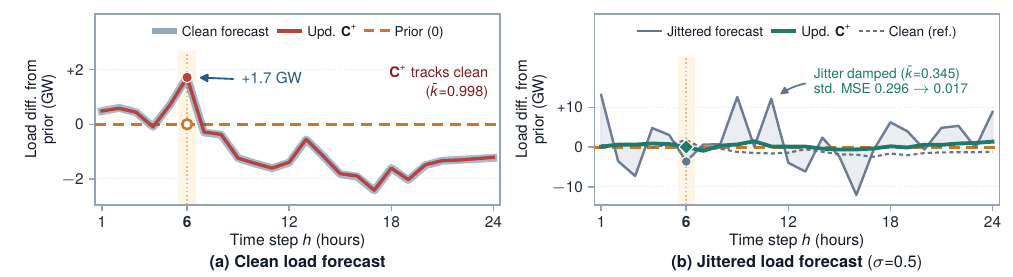}
\caption{\textbf{Decoded physical load-difference denoising on the FR case window ($H{=}24$).} System load forecast relative to \miro{}'s predicted covariates $\mathbf{C}^-$ (GW) on the same window as Figure~\ref{fig:fr_case}. \textbf{(a)}~Under clean forecasts ($\bar{k}{=}0.998$), updated $\mathbf{C}^+$ closely tracks the external load deviation ($+1.7$\,GW at $h{=}6$). \textbf{(b)}~Under synthetic jitter ($\sigma{=}0.5$, $\bar{k}{=}0.345$), $\mathbf{C}^+$ damps erratic excursions back toward $\mathbf{C}^-$ (standardized load MSE $0.296 \to 0.017$ vs.\ $0.011$ for $\mathbf{C}^-$).}
\label{fig:app_denoising}
\end{figure}

\textbf{Internal gain dynamics and qualitative examples.}
Across the FR test set ($H{=}24$, single seed), raising jitter from $\sigma{=}0.0$ to $0.5$ increases mean forecast scale $\bar{r}$ nearly $100\times$ (from $0.020$ to $1.911$) and contracts mean update gain $\bar{k}$ monotonically from $0.979$ to $0.321$ (with $0.391$ under drift and $0.000$ under outage). By contrast, the mean target gate $\bar{g}$ stays nearly open ($0.993$ clean, $0.984$ jitter, $0.966$ drift, and $0.000$ outage) because Equation~\eqref{eq:rf_gate} pools the channel maximum; \miro{} thus keeps target revision active while reading a more conservatively updated $\mathbf{C}^+$. Posterior scale $\bar{p}^+$ rises toward prior scale $\bar{p}$ ($0.012$ clean, $0.431$ jitter, and $0.694$ outage), while \miro{} MSE ($0.281$--$0.310$) remains below the prior ($0.344$). Figures~\ref{fig:app_microscope} and~\ref{fig:app_denoising} detail step-wise $\bar{k}_h$, $\bar{p}_h^+$, and decoded GW load differences on the Figure~\ref{fig:fr_case} window.

\begin{figure}[!htb]
\centering
\includegraphics[width=\textwidth]{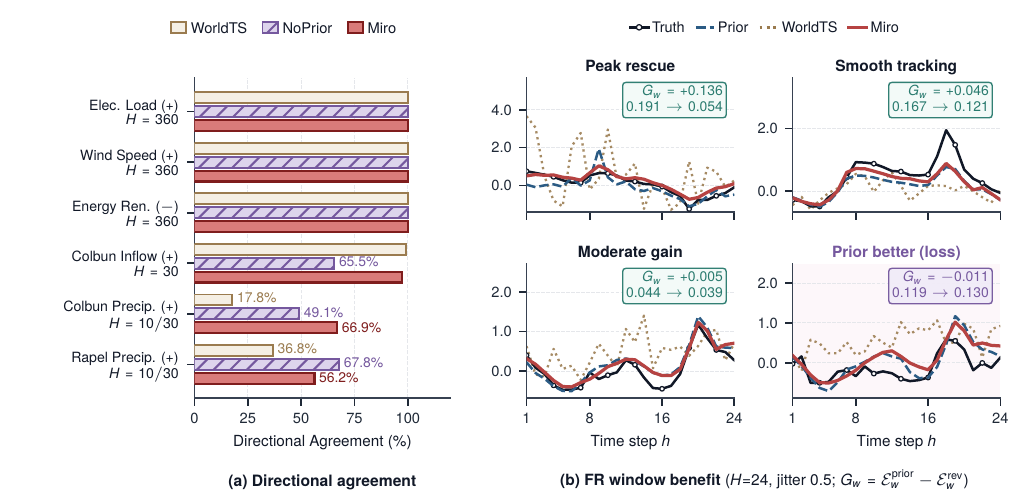}
\caption{\textbf{Directional agreement and qualitative trajectory examples.} \textbf{(a)}~Expected-sign agreement under $\pm 0.5\,\mathrm{SD}$ covariate shifts across six domains. \textbf{(b)}~Four noisy FR ($H{=}24$, jitter $0.5$) test windows comparing three forecast improvements with one failure case where the prior was more accurate.}
\label{fig:app_cases}
\end{figure}

Under $\pm 0.5\,\mathrm{SD}$ covariate shifts across six domains (Figure~\ref{fig:app_cases}a), \miro{} matches the expected physical sign nearly $100\%$ on load and wind ($89.1\%$--$100\%$ Energy renewables) and improves over WorldTS on hydro precipitation (Colbun $66.9\%$ vs.\ $17.8\%$; Rapel $56.2\%$ vs.\ $36.8\%$, behind NoPrior $67.8\%$). Figure~\ref{fig:app_cases}b compares three noisy FR improvements against one failure where the prior was closer.

\FloatBarrier

\FloatBarrier

\FloatBarrier
\textbf{Extended scope notes.}
Three empirical boundaries complement Section~\ref{sec:conclusion}. First, in our stress tests, clean-trained frozen-prior heads reverse under unseen noise, whereas corruption-aware training preserves positive mean interaction (Table~\ref{tab:factorial_2x2}). Second, supervised Free+Aux matches \miro{} on frozen-decoder recovery and direct clean-state replacement, whereas prior anchoring separates on noisy decoded covariates, outage decodability, and missing-step fidelity (Tables~\ref{tab:partial_horizon} and~\ref{tab:cpost_study}). Third, diagonal update-gain estimation leaves prior--forecast cross-covariance ($\gamma{\neq}0$) and cross-channel wind correlations unmodeled.

\end{document}